\documentclass{article}

\PassOptionsToPackage{numbers}{natbib}
\usepackage[main, final]{neurips_2026}

\usepackage[utf8]{inputenc}
\usepackage[T1]{fontenc}
\usepackage{hyperref}
\usepackage{url}
\usepackage{booktabs}
\usepackage{amsfonts}
\usepackage{nicefrac}
\usepackage{microtype}
\usepackage{xcolor}

\usepackage{amsmath}
\usepackage{mathtools}
\usepackage{pifont}
\usepackage{multicol}
\usepackage{multirow}
\usepackage{makecell}
\usepackage{colortbl}
\usepackage{float}

\hypersetup{
    colorlinks = true,
    linkcolor  = red,
    urlcolor   = magenta,
    citecolor  = cyan,
}
\definecolor{mygray}{gray}{0.94}
\definecolor{lightgray}{gray}{0.75}
\definecolor{first}{rgb}{1,0.7,0.7}
\definecolor{second}{rgb}{1,0.85,0.7}
\definecolor{third}{rgb}{1,1,0.8}
\definecolor{none}{rgb}{1,1,1}

\newcommand{\name}{\textsc{JAG}}
\newcommand{\no}{{\textcolor[rgb]{0.8,0,0}{\ding{55}}}}
\newcommand{\ye}{{\textcolor[rgb]{0,0.8,0}{\ding{52}}}}
\newcommand{\na}{{\textcolor[rgb]{0,0,0.8}{\ding{52}\rotatebox[origin=c]{-9.2}{\kern-0.7em\ding{55}}}}}

\newcommand{\tighthl}[2]{
  \begingroup
  \setlength{\fboxsep}{0pt}
  \colorbox{#1}{\strut #2}
  \endgroup
}

\title{Spatially-Grounded Long Video Generation \\ with Self Geometry Forcing}

\author{
Chenguo Lin$^{1}$, Panwang Pan$^{2}$, Bowen Xue$^{3}$, Ruijie Lu$^{1}$, \\ \textbf{Yuchen Lin$^1$, Chenxin Li$^4$, Brandon Y. Feng$^5$, Yadong Mu$^1$} \\
$^1$Peking University, $^2$Xiamen University, $^3$Stanford University, $^4$CUHK, $^5$MIT \\
\textbf{\url{https://chenguolin.github.io/projects/jag}}
}

\begin{document}

\maketitle

\begin{figure*}[h]
  \centering
  \includegraphics[width=\textwidth]{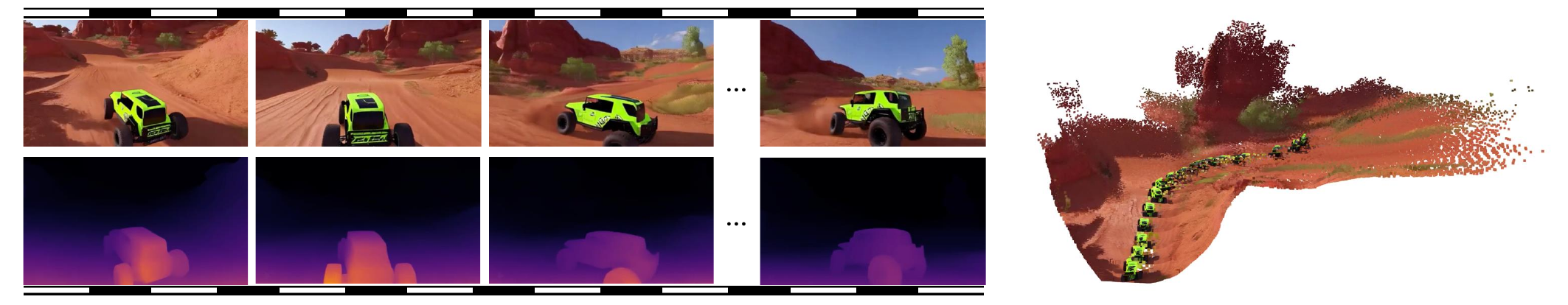}
  \caption{\textbf{Overview}. \name{} is a spatially-grounded causal video diffusion model.
  Under interactive camera control, it streams long videos with coherent appearance and geometry in real time.}
  \label{fig:teaser}
  \vspace{-0.1cm}
\end{figure*}

\begin{abstract}
    Recent video generative models can produce photorealistic short clips, but struggle with long-horizon generation under dynamic camera control, often suffering from viewpoint drift, geometric inconsistency, and error accumulation.
We propose \underline{\textbf{J}}oint \underline{\textbf{A}}ppearance-\underline{\textbf{G}}eometry Diffusion Transformer (\textbf{\name{}}), a spatially-grounded causal video diffusion model that explicitly integrates 3D perception for long and consistent video generation.
It adopts a novel \textbf{dual-branch causal architecture} that jointly models visual appearance and scene geometry.
Building upon this formulation, we introduce \textbf{Self Geometry Forcing}, a geometry-aware distillation scheme that conditions current generation on self-predicted geometric structures as persistent long-term memory and imposes self-verified geometric rewards on intermediate rollouts, effectively mitigating error accumulation over long horizons.
Extensive experiments show that \name{} can generate long videos with superior coherent appearance and geometry at constant per-frame computation, improving long-horizon controllability, geometric consistency, and visual fidelity over previous state-of-the-art methods.

\end{abstract}

\section{Introduction}\label{sec:intro}

Advanced video world models~\citep{genie2,genie3} have demonstrated the potential of video generative models as simulators for the real world.
However, most video diffusion models focus on visually appealing short clips~\citep{yang2024cogvideox,kong2024hunyuanvideo,jin2024pyramidal,wan2025wan,gao2025seedance}, rather than controllable, long-horizon, and physically grounded generation.
World modeling requires: (1) \textbf{controllability}, enabling accurate action- or camera-driven scene evolution, (2) \textbf{explorability}, supporting extendable and long-horizon generation, and (3) \textbf{consistency}, maintaining coherent appearance and geometry across frames.

Prior studies~\citep{wang2024motionctrl,he2024cameractrl,he2025cameractrlii,li2025realcam,team2025aether,huang2025voyager,li2025vmem,li2025hunyuan} have explored incorporating spatial cues into conditional video generation with actions or camera trajectories.
But they typically use bidirectional attention over short clips, limiting their scalability to long sequences and streaming scenarios.
For long-horizon generation, several recent works~\citep{chen2024diffusion,zhou2025taming,chen2025skyreelsv2,huang2025self,he2025matrix,yang2025longlive,liu2025rolling} propose to fine-tune or distill bidirectional diffusion models into causal counterparts, leveraging key-value (KV) caches and sliding window attention for explorable and efficient inference.
However, these methods merely emphasize visual continuity while largely neglecting explicit 3D geometric coherence, leading to accumulated viewpoint drift and inconsistent cross-view structure over long horizons.

To address these challenges, we present \underline{\textbf{J}}oint \underline{\textbf{A}}ppearance-\underline{\textbf{G}}eometry Diffusion Transformer (\textbf{\name{}}), a spatially-grounded causal video diffusion model for consistent long video generation.
When viewpoints evolve, maintaining coherent appearance depends on capturing and propagating the underlying geometric correspondences across frames.
Thus, \name{} adopts a \textbf{dual-branch causal architecture} that jointly models visual appearance and scene geometry within a unified auto-regressive diffusion process.
Specifically, alongside a standard video diffusion transformer (DiT) branch~\citep{peebles2023scalable}, a geometry branch predicts geometric signals
directly from noisy latents.
To effectively leverage 3D priors, this branch is initialized from a model pretrained on large-scale geometric datasets~\citep{lin2025depth} and adapted to operate on the diffusion latent space.
The two branches are coupled bidirectionally at every layer, so that explicit geometry directly conditions visual denoising.

Building on the dual-branch formulation, we further introduce \textbf{Self Geometry Forcing}, which leverages explicit 3D perception in self-supervised post-training.
While the Self Forcing paradigm~\citep{huang2025self} primarily aligns appearance distributions via self-rollouts, we reformulate it in a geometry-grounded manner by conditioning each generation step on its own predicted historical 3D structure as persistent long-term spatial memory.
Moreover, geometry predictions are used as self-verified rewards to enforce viewpoint compliance and cross-view consistency during intermediate rollouts, effectively stabilizing long-horizon generation, mitigating viewpoint drift, and preserving spatial coherence under dynamic camera motion.

Owing to the flexible and unified appearance-geometry modeling, \name{} enables accurate viewpoint control in streaming video generation, while preserving high visual fidelity and long-range spatial consistency.
We conduct a comprehensive evaluation of \name{} using both perceptual and geometry-aware metrics, covering short and long horizon settings.
Extensive quantitative and qualitative results demonstrate that \name{} outperforms strong bidirectional and causal baselines across hundreds of frames, exhibiting reduced viewpoint drift and improved geometric coherence.
Detailed ablation studies validate the effectiveness of each core design component.

\vspace{-0.2cm}

\section{Related Work}\label{sec:related}

\vspace{-0.1cm}

\subsection{Long Video Generation}

\vspace{-0.1cm}

Most existing video generation models are limited to producing only a few seconds of content~\citep{yang2024cogvideox,kong2024hunyuanvideo,wan2025wan,team2025longcat}.
To extend generation to longer horizons, recent studies have shifted from bidirectional diffusion to auto-regressive modeling~\citep{chen2024diffusion,song2025history}.
CausVid~\citep{yin2025causvid} distills bidirectional video diffusion models into causal ones using distribution matching distillation (DMD)~\citep{DMD,yin2024improved}, while Self Forcing~\citep{huang2025self} further mitigates exposure bias by training causal generators to condition on their own imperfect past predictions.
Subsequent works enhance this paradigm through reinforcement learning~\citep{cui2025self,lu2025reward}, rolling denoising~\citep{liu2025rolling}, sliding window with global sink~\citep{yang2025longlive}, or sophisticated context selection or compression strategies~\citep{hong2025relic,sun2025worldplay}, enabling minute-level video generation.
Orthogonal to causal modeling, another line of work focuses on scalable context compression for long-video conditioning.
FramePack~\citep{zhang2025framepack} encodes arbitrarily many frames into fixed-dimensional representations, while TTTVideo~\citep{TTTvideo} and LaCT~\citep{TTT} leverage test-time training~\citep{sun2024learning} to adaptively encode historical context during inference.
LCT~\citep{LCT} extends single-shot video diffusion models to multi-shot long-video generation by conditioning on all preceding shots, while Mixture-of-Context~\citep{cai2025moc} further formulates long-context generation as internal information retrieval with sparse attention routing for long-term memory.
Despite significant progress, these methods primarily emphasize visual continuity and temporal scalability, while largely neglecting explicit 3D geometric structure.
As a result, they remain prone to error accumulation and spatial inconsistency under long-horizon generation, limiting their suitability for world modeling with dynamic camera motion.

\vspace{-0.1cm}

\subsection{Spatially-aware World Modeling}

\vspace{-0.1cm}

For controllable world modeling, early studies~\citep{he2024cameractrl,bahmani2024vd3d,bahmani2025ac3d,he2025cameractrlii} inject camera information into diffusion models via architectural designs, such as addition, concatenation, or ControlNet~\citep{zhang2023adding}.
To further encourage spatial awareness, some approaches jointly generate RGB and depth latents~\citep{zhang2025world,team2025aether,cao2025uni3c,huang2025voyager,chen2025deepverse,chen20254dnex} or incorporate a 3D module trained from scratch~\citep{dai2025fantasyworld}, while others reconstruct explicit 3D representations
to maintain view consistency across frames~\citep{yu2024viewcrafter,ma2025you,ren2025gen3c,chen2025flexworld,wu2025video}.
Recent methods also explore selection-based memory mechanisms that retrieve relevant contexts via field-of-view overlap~\citep{li2025vmem,xiao2025worldmem,yu2025context}.
Geometry Forcing~\citep{wu2025geometry} injects geometry implicitly by aligning intermediate diffusion features with a frozen 3D reconstruction model~\citep{wang2025vggt}.
Long-term spatial memory~\citep{wu2025video} and GEN3C~\citep{ren2025gen3c} instead keep explicit point-cloud memories, but build them with external estimators applied to generated frames.
\name{} differs along both axes: it predicts explicit depth and camera in-network from the same noisy latents, which keeps all chunks in one coordinate frame and turns geometry into self-verified rewards.
Moreover, most of these methods operate on short bidirectional contexts, whereas \name{} targets streaming generation over hundreds of frames.

\section{Method}\label{sec:method}

\vspace{-0.1cm}

\subsection{Problem Statement}

\vspace{-0.1cm}

Given streaming interactive signals $\{\mathbf{u}^s\coloneqq(\mathbf{C}^s,\mathbf{T}^s)\}_{s=1}^{S\rightarrow\infty}$, where $\mathbf{C}^s$ and $\mathbf{T}^s$ denote the camera parameters and textual prompt at state $s$, we aim to generate a long video frame sequence $\{\mathbf{F}^s\}_{s=1}^{S\rightarrow\infty}$ in an auto-regressive manner, while preserving visual continuity and physically plausible spatial structure.
Formally, we model the distribution:
\begin{equation}
    p(\mathbf{F}^{1:S} \mid \mathbf{u}^{1:S})\coloneqq
    \prod_{s=1}^{S}p(\mathbf{F}^s \mid \mathbf{F}^{<s}, \mathbf{u}^{\le s}).\label{equ:dist}
\end{equation}\vspace{-0.4cm}

The challenge stems from two aspects: (1) \textbf{lack of spatial awareness}, where visual-only denoising yields geometrically inconsistent and physically implausible content under dynamic camera motion, and (2) \textbf{error accumulation}, where long-horizon generation progressively suffers from historical forgetting and spatial drift.

We propose \name{} with two components: (1) a \textbf{spatially-grounded causal architecture} (Section~\ref{subsec:architecture}) that jointly models visual appearance and scene geometry within a unified auto-regressive diffusion process, and (2) \textbf{Self Geometry Forcing} (Section~\ref{subsec:forcing}), a self-supervised post-training scheme with self-conditioned 3D memory and self-verified geometric rewards.

\subsection{Spatially-grounded Causal Generation}\label{subsec:architecture}

\subsubsection{Dual-branch Architecture}\label{subsubsec:dual}
Given noisy video diffusion latents $\mathbf{X}_t^s$ at timestep $t$ and state $s$, obtained from video frames $\mathbf{F}$ via a pretrained video VAE~\citep{wan2025wan}, we decompose denoising into two coupled sub-tasks: (i) recovering visual appearance and (ii) inferring the underlying 3D structure that explains the observation.
Instead of a single denoising function $f_\theta(\mathbf{X}_t^s, t, \mathbf{u}^s)$, we adopt a dual-branch formulation:
\begin{equation}
\hat{\mathbf{X}}_0^s = f^{\text{app}}_\theta(\mathbf{X}_t^s, t, \mathbf{u}^s, \mathbf{Z}_t^s), \quad
\hat{\mathbf{Z}}_0^s = f^{\text{geo}}_\phi(\mathbf{X}_t^s, t, \mathbf{u}^s),
\end{equation}
where the appearance branch $f^{\text{app}}_\theta(\cdot)$ predicts denoised visual latents, and the geometry branch $f^{\text{geo}}_\phi(\cdot)$ estimates explicit geometric attributes $\hat{\mathbf{Z}}_0^s$ (e.g., depth and camera rays) from the same noisy inputs.

\vspace{-0.2cm}
\paragraph{Dual-branch Interaction}
As the DiT backbone progressively removes noise across
layers, to expose the geometry branch to meaningful features, the two branches share early transformer layers of the DiT backbone and then specialize in appearance denoising and geometric reasoning, respectively.
They further interact at each layer through lightweight bidirectional residual connections:
\begin{equation}
\mathbf{X}'_i = \mathbf{X}_i + f_{\xi_{\text{app}}}([\mathbf{X}_i, \mathbf{Z}_i]),\
\mathbf{Z}'_i = \mathbf{Z}_i + f_{\xi_{\text{geo}}}([\mathbf{X}_i, \mathbf{Z}_i]),
\end{equation}
where $i$ indexes network layers and $[\cdot,\cdot]$ denotes dimension-wise concatenation.
$t$ and $s$ are omitted here for simplicity.
The interaction module enables geometric cues to guide visual denoising while appearance features provide contextual grounding for geometry estimation.

\vspace{-0.2cm}
\paragraph{Geometric Priors}
Different from previous studies that either compress geometric attributes into latent space~\citep{team2025aether,huang2025voyager,chen20254dnex} or train 3D modules from scratch~\citep{dai2025fantasyworld}, to leverage strong geometric priors, we initialize the geometry branch with an advanced 3D foundation model, Depth-Anything-3 (DA3)~\citep{lin2025depth}.
A linear layer adapts diffusion features to the geometry encoder input, with the encoder fine-tuned and the original decoding heads frozen.
Thus, the geometry branch learns to map noisy diffusion latents into the original geometric feature space, enabling reliable depth and camera prediction without re-learning 3D perception from scratch.
Note that \emph{joint} refers to modeling appearance and geometry within one causal process: appearance is denoised, while geometry is regressed from the same latents, which yields clean depth and camera after every causal step for memory and rewards.

\vspace{-0.2cm}

\subsubsection{Causal Diffusion}\label{subsubsec:causal}
To support explorable and interactive video generation, we adopt a causal diffusion formulation that factorizes the video distribution along the temporal order (Equation~\ref{equ:dist}).
Each conditional state $p(\mathbf{X}^s \mid \mathbf{X}^{<s}, \mathbf{Z}^{<s}, \mathbf{u}^{\le s})$ and $p(\mathbf{Z}^s \mid \mathbf{Z}^{<s}, \mathbf{X}^{<s}, \mathbf{u}^{\le s})$ is generated progressively by the proposed dual-branch diffusion process and conditioned only on previously generated content.
During training, chunk-wise sparse attention masks are applied to all self-attention layers in both branches, where each noised latent $\mathbf{X}^s_t$ and $\mathbf{Z}^s_t$ attends only to itself and historical observations $\mathbf{X}^{<s}_{t'}$ and $\mathbf{Z}^{<s}_{t'}$ at random noise levels $t'$, following the diffusion forcing paradigm~\citep{chen2024diffusion,song2025history}.

\vspace{-0.2cm}
\paragraph{Sliding Window and Frame Sink}
To handle the growing context in long-horizon generation, we replace causal attention with \emph{sliding window attention} in both branches, which bounds memory and computation while retaining local temporal continuity.
Similar to LLMs~\citep{xiao2024efficient,han2024lm}, we find that the first generated chunk plays a critical role in maintaining global coherence, encoding scene layout, appearance statistics, and illumination.
Moreover, for the geometry branch, it additionally defines the canonical coordinate system and spatial scale.
Accordingly, we retain all tokens of the first chunk in the attention window as \emph{frame sink}, providing a stable global reference throughout generation.

\vspace{-0.2cm}
\paragraph{Re-RoPE}
To avoid extrapolation issues when combining the frame sink and window attention with rotary positional embeddings (RoPE)~\citep{su2024roformer}, we discard absolute temporal indices and dynamically re-assign positional encodings within the attention window, coined as \emph{re-RoPE}.
This ensures that \textbf{both} training and inference operate within a fixed positional range, preserving the influence of critical past frames and enabling robust long-horizon extrapolation.

\begin{figure*}[t]
    \begin{center}
    \includegraphics[width=\textwidth]{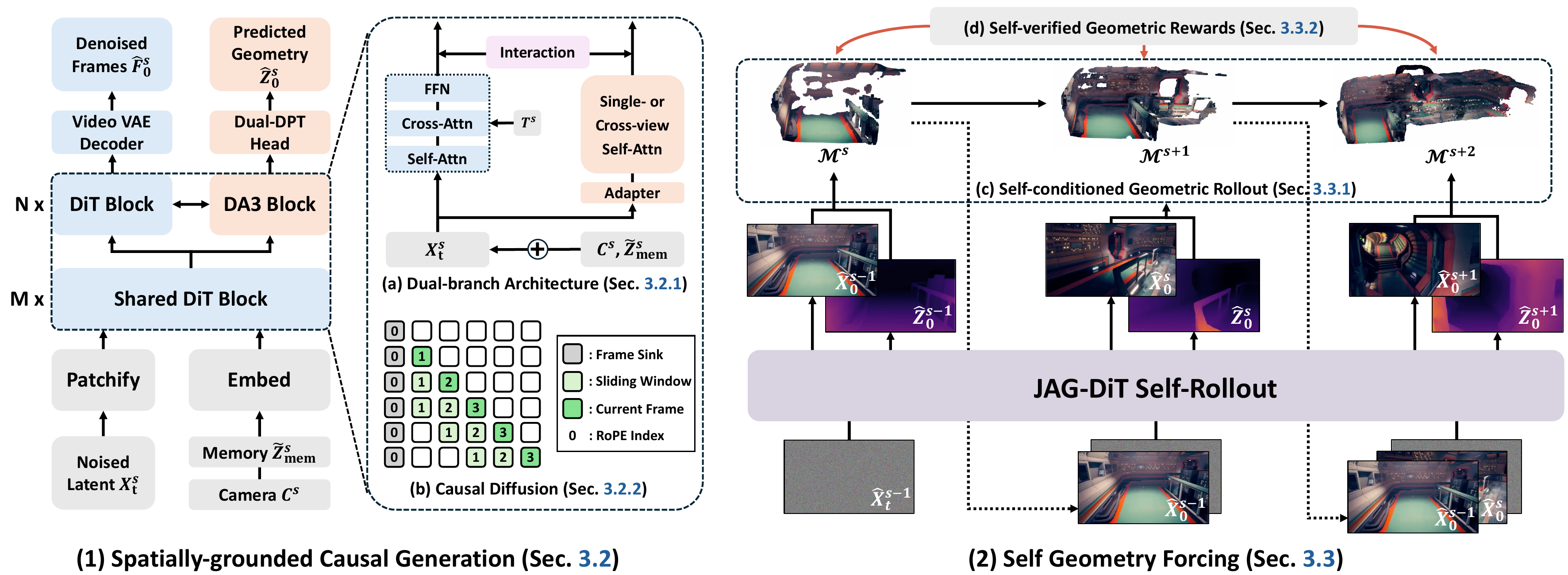}
    \end{center}
    \vspace{-0.2cm}
    \caption{\textbf{\name{} Framework} includes two components: (1) \textbf{Spatially-grounded Causal Generation} (Section~\ref{subsec:architecture}) that jointly models visual appearance and scene geometry within a unified causal diffusion process, and (2) \textbf{Self Geometry Forcing} (Section~\ref{subsec:forcing}), a self-supervised post-training scheme with self-conditioned persistent spatial memory and self-verified geometric rewards.}
    \label{fig:model}
    \vspace{-0.2cm}
\end{figure*}

\vspace{-0.1cm}

\subsection{Self Geometry Forcing}\label{subsec:forcing}

\vspace{-0.1cm}

\subsubsection{Preliminary: Self Forcing}
Parallel training for auto-regressive generation suffers from a pronounced train-test gap~\citep{schmidt2019generalization}, as the context during training differs from the self-generated history encountered at inference time.
Self Forcing~\citep{huang2025self} mitigates this issue by conditioning each step on self-rollout predictions, thereby exposing the model to its own generation distribution.
Combined with Distribution Matching Distillation (DMD) loss~\citep{yin2024improved,yin2025causvid}, it aligns the holistic video-level distribution of causal generations with that of a bidirectional teacher:
\begin{equation}
    \nabla_{\theta}\mathcal{L}_{\text{DMD}}(\theta) \approx -\mathbb{E}_{\hat{\mathbf{X}}_0,t}\left[\big(S_{\text{real}}(\hat{\mathbf{X}}_0,t)-S_{\text{fake}}(\hat{\mathbf{X}}_0,t)\big)\frac{\partial \hat{\mathbf{X}}_0}{\partial \theta}\right],
    \label{equ:dmd}
\end{equation}
where $S_{\text{real}}$ and $S_{\text{fake}}$ denote the score functions~\citep{song2021score} of the frozen bidirectional teacher and its replica trained online with outputs of the student generator $f_\theta$.

Thanks to the dual-branch design in Section~\ref{subsec:architecture}, spatial awareness can be explicitly endowed into the distillation process, a direction largely unexplored by prior causal distillation methods.
Based on this insight, we introduce \emph{Self Geometry Forcing},
which extends Self Forcing from purely visual alignment to geometry-aware distillation from two complementary perspectives: (i) long-term spatial memory (Section~\ref{subsubsec:memory}) and (ii) accurate long-horizon control (Section~\ref{subsubsec:reward}).

\subsubsection{Self-conditioned Geometric Rollout}\label{subsubsec:memory}
A key limitation of Self Forcing is that its historical context is implicitly encoded only through recent visual tokens within a limited context window, which is insufficient for preserving global spatial structure over long horizons.
Leveraging the explicit geometry predicted via the dual-branch architecture, we introduce a \emph{persistent spatial memory} that enables geometry-conditioned self-rollouts.
Specifically, we maintain a memory state $\mathcal{M}^S$ that aggregates 3D structures inferred from previous self-rollouts as a set of geometry primitives $\mathbf{G}^s$ throughout inference:
\begin{equation}
    \mathcal{M}^S \coloneqq \{\mathbf{G}^s\}_{s=1}^{S-1}
    = \left\{\pi\!\left(h_{\text{depth}}(\hat{\mathbf{Z}}^s_0),\, h_{\text{cam}}(\hat{\mathbf{Z}}^s_0)\right)\right\}_{s=1}^{S-1},
\end{equation}
where $\pi(\cdot)$ denotes a confidence-filtered unprojection into a canonical world coordinate system, and $h_{\text{depth}}$ and $h_{\text{cam}}$ are the frozen depth and camera heads of the geometry branch.

\vspace{-0.2cm}
\paragraph{Memory Read}
At the rollout step $s$, we retrieve relevant spatial context by rendering the persistent memory into the current target viewpoint $\mathbf{C}^s$:
\begin{equation}
    \tilde{\mathbf{Z}}^s_{\text{mem}} \coloneqq \mathcal{R}(\mathcal{M}^s, \mathbf{C}^s),
\end{equation}
where $\mathcal{R}(\cdot)$ denotes a differentiable projection operator.
The retrieved memory $\tilde{\mathbf{Z}}^s_{\text{mem}}$ conditions both the appearance and geometry branches during self-rollout generation:
\begin{equation}
    (\hat{\mathbf{X}}_0^s, \hat{\mathbf{Z}}^s_0)
    = f_{\theta,\phi}(\mathbf{X}_t^s, \mathbf{Z}_t^s \mid \mathbf{X}^{<s}_0, \tilde{\mathbf{Z}}^s_{\text{mem}}, \mathbf{u}^s).
\end{equation}

\vspace{-0.2cm}
\paragraph{Memory Update}
The new predicted geometry $\hat{\mathbf{Z}}^s_0$ is unprojected into a candidate point set $\mathcal{P}^s\!=\!\{(\mathbf{x}_i, \mathbf{c}_i, \alpha_i)\}$ (3D position, RGB tuple from the appearance branch, confidence) and merged with $\mathcal{M}^s$ via a voxelized confidence-weighted update:
\begin{equation}
    \mathcal{M}^{s+1} \coloneqq \mathcal{U}(\mathcal{M}^s, \hat{\mathbf{Z}}^s_0)
    = \big\{\rho\!\cdot\!\alpha_v\!\cdot\![\![\alpha_v\!>\!\tau]\!]\,p_v\ \big|\ p_v = \arg\max_{p\in\mathcal{B}_v}\alpha(p)\big\},
\end{equation}
where $\mathcal{B}_v$ is the set of candidate and existing points falling into voxel $v$, the inner $\arg\max$ keeps the highest-confidence sample at each voxel, $\rho\!\in\!(0,1)$ exponentially decays older points to bound memory size, and $[\![\alpha_v\!>\!\tau]\!]$ prunes low-confidence outliers.
When new and stale points fall into the same voxel, the update keeps the more confident observation, which suppresses ghost trails.

Complementing sliding-window attention for local temporal coherence, the persistent memory preserves a holistic and compact global scene representation beyond the window range, mitigating forgetting and spatial drift during long-horizon generation.

\subsubsection{Self-verified Geometric Rewards}\label{subsubsec:reward}
Beyond providing persistent spatial memory, the geometry branch produces physically interpretable signals and naturally serves as a self-verified reward model.
Quantitatively evaluating viewpoint compliance and cross-view consistency of online generations, it provides feedback that can be leveraged via reward feedback learning~\citep{lee2023aligning,xu2023imagereward,liu2025improving} to reinforce controllability during self-rollouts.

\vspace{-0.2cm}
\paragraph{Viewpoint Compliance Reward}
At each rollout step $s$, the generation is conditioned on camera parameters $\mathbf{C}^s=(\mathbf{K}^s,\mathbf{R}^s,\mathbf{t}^s)$, comprising intrinsics $\mathbf{K}^s$ and extrinsics $[\mathbf{R}^s|\mathbf{t}^s]$.
Meanwhile, the geometry branch also predicts the corresponding camera parameters $\hat{\mathbf{C}}^s_0$ from noisy diffusion latents.
This enables a self-consistent score that penalizes deviations from the intended control signal:
\begin{equation}
    r_{\text{cam}}^s \coloneqq -\|\hat{\mathbf{C}}^s_0 - \mathbf{C}^s\|_2,
\end{equation}
encouraging accurate viewpoint following and mitigating long-horizon camera drift.

\vspace{-0.2cm}
\paragraph{Cross-view Consistency Reward}
The predicted depth $\hat{\mathbf{D}}^s_0$ and camera $\hat{\mathbf{C}}^s_0$ unproject the source frame $D(\hat{\mathbf{X}}_0^{s})$ into a colored 3D point cloud $\hat{\mathbf{P}}^s_0$ in the canonical world coordinate, where each 3D point carries the RGB value of its source pixel.
Rendering this colored point cloud into a different conditioning viewpoint $\mathbf{C}^{s'}$ yields a reprojected image $\hat{\mathbf{I}}^{s\rightarrow s'}_0 \coloneqq \pi(\hat{\mathbf{P}}^s_0, \mathbf{C}^{s'})$ that should agree with the appearance-branch prediction at $s'$, giving a photometric reward:
\begin{equation}
    r_{\text{cross}}^{s\rightarrow s'} \coloneqq -\big\|\hat{\mathbf{I}}^{s\rightarrow s'}_0 - D(\hat{\mathbf{X}}_0^{s'})\big\|_2,
\end{equation}
where $D(\cdot)$ denotes the video VAE decoder.
Since cross-view consistency does not hold for moving objects across timestamps, we compute this reward only over high-confidence depth regions predicted by the geometry branch, which predominantly correspond to static scene structure.

\vspace{-0.2cm}
\paragraph{Reward-driven Distillation}
Together, the combined geometric reward $r_{\text{geo}} \coloneqq r_{\text{cam}} + \lambda\cdot r_{\text{cross}}^{s\rightarrow s'}$ serves as self-verified feedback during self-forced rollouts.
This reward is integrated into the distillation process via reward feedback learning (ReFL)~\citep{xu2023imagereward,liu2025improving}, reinforcing generations that are both visually plausible and geometrically consistent.
Importantly, all rewards are computed from the model's own predictions without external supervision.

\vspace{-0.2cm}
\subsection{Training Procedure}

\begin{figure*}[t]
    \begin{center}
    \includegraphics[width=\textwidth]{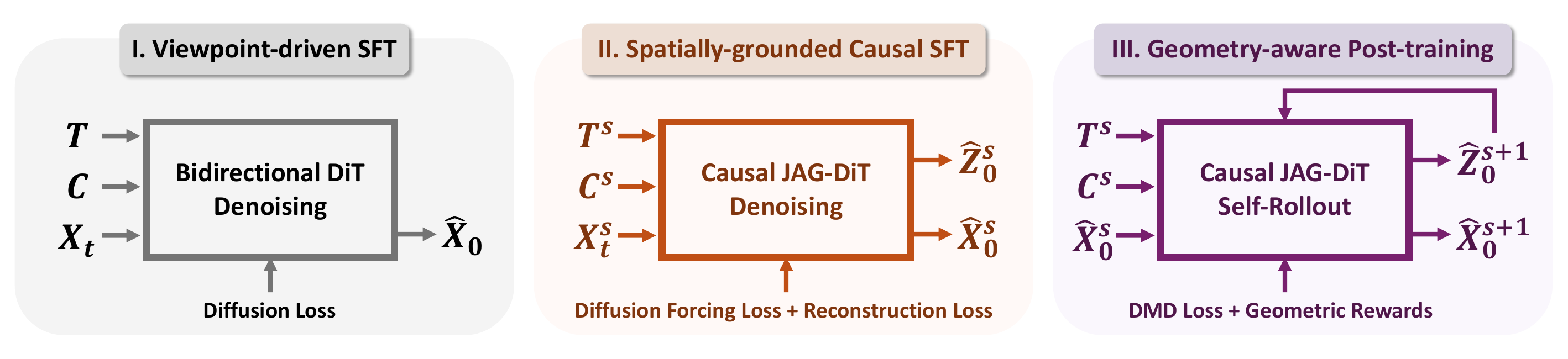}
    \end{center}
    \vspace{-0.2cm}
    \caption{\textbf{Training Procedure of \name{}} involves three stages: (1) \textbf{Viewpoint-driven SFT} that endows controllability to a basic text-to-video bidirectional diffusion model, (2) \textbf{Spatially-grounded Causal SFT} that incorporates geometric priors by a dual-branch design and enables auto-regressive inference (Section~\ref{subsec:architecture}), and (3) \textbf{Geometry-aware Post-training} that mitigates train-test gap and long-horizon drift by Self Geometry Forcing (Section~\ref{subsec:forcing}). More training details are provided in Appendix~\ref{apx:training}.}
    \label{fig:training}
    \vspace{-0.2cm}
\end{figure*}

As shown in Figure~\ref{fig:training}, the training procedure of \name{} includes three stages that progressively transition the model from bidirectional short-video generation to geometry-aware long-horizon causal synthesis: (1) \textbf{viewpoint-driven SFT} that introduces Pl\"ucker camera control to a T2V base, (2) \textbf{spatially-grounded causal SFT} that adds the geometry branch and chunk-wise causal attention with explicit depth and camera supervision, and (3) \textbf{geometry-aware post-training} that applies Self Geometry Forcing using the Stage~I model as the bidirectional teacher.
Per-stage objectives, design rationale, and training details are provided in Appendix~\ref{apx:training}.

\vspace{-0.2cm}
\section{Experiments}\label{sec:exp}

\begin{figure*}[t]
    \begin{center}
    \includegraphics[width=\textwidth]{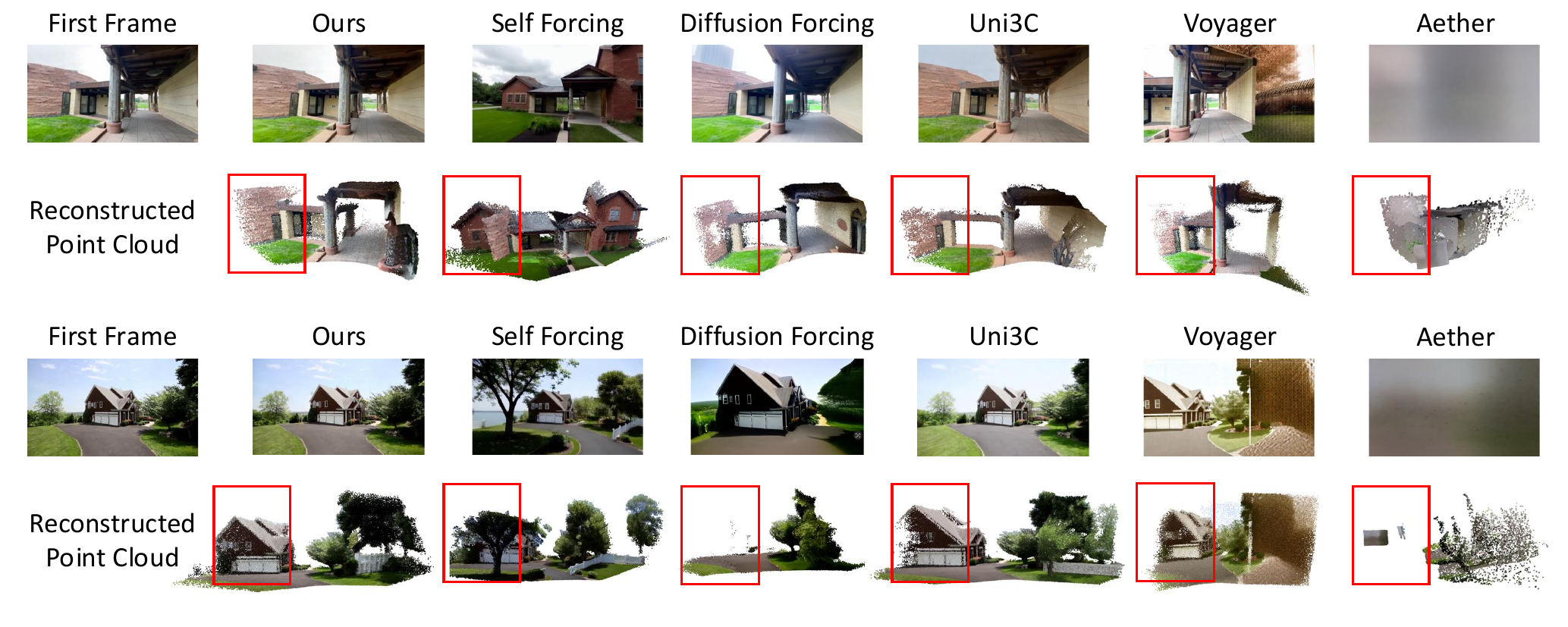}
    \end{center}
    \vspace{-0.5cm}
    \caption{\textbf{Qualitative Comparisons} on $201$-frame cycle trajectories. Top: frames generated when the camera returns to the first viewpoint. Bottom: point clouds reconstructed from the generated videos, with red boxes marking the first-frame region. More results are in Appendix~\ref{apx:vis}.}
    \label{fig:comparison}
    \vspace{-0.1cm}
\end{figure*}

\vspace{-0.2cm}
\subsection{Experimental Settings}

\paragraph{Implementation}
Wan2.1-T2V-1.3B~\citep{wan2025wan} is adopted as the base model for fine-tuning and the teacher model in distillation.
Geometry branch in \name{} is initialized from the pretrained Depth-Anything-3-LARGE~\citep{lin2025depth}, with a fine-tuned backbone and frozen decoding heads.
We choose it over VGGT~\citep{wang2025vggt} for its stronger camera and depth accuracy, its single-ViT interface that attaches to the DiT through a lightweight adapter, and its training data spanning static and dynamic scenes.
As described in Section~\ref{subsubsec:causal}, we perform chunk-wise causal modeling, where each chunk consists of $3$ latent frames for both branches.
Consequently, each auto-regressive step generates three latent frames with geometric attributes, and causality is enforced between chunks.
Frame sink and sliding window sizes are set to $3$ and $9$ respectively, resulting in the KV cache holding tokens for $12$ latent frames.
All models are trained with the AdamW optimizer~\citep{loshchilov2017decoupled}, and full hyperparameters and training compute are listed in Appendix~\ref{apx:compute}.
To improve GPU memory and computational efficiency, we adopt several techniques, including gradient checkpointing~\citep{chen2016training}, DeepSpeed~\citep{rasley2020deepspeed}, and BF16 mixed precision.
Inference efficiency is reported in Table~\ref{tab:efficiency}.

\vspace{-0.2cm}
\paragraph{Datasets}
We curate a high-quality and diverse training dataset by combining RealEstate10K~\citep{RealEstate10k}, DL3DV~\citep{ling2024dl3dv}, and MiraData~\citep{ju2024miradata}, comprising about 80K, 10K, and 10K videos, respectively.
These datasets cover a wide range of real-world scenes with high visual quality, featuring both complex camera motions and dynamic object movements.
To support text-conditioned generation and geometry-aware supervision, we construct a unified annotation pipeline for the entire dataset.
All videos are captioned using Qwen2.5-VL~\citep{Qwen-VL}, while dense metric depth maps and camera trajectories are annotated using a nested Depth-Anything-3-GIANT-LARGE-1.1~\citep{lin2025depth} framework, producing pixel-wise depth maps with confidence estimates and accurate camera intrinsics and extrinsics.
Evaluation uses held-out test scenes from the same three datasets, disjoint from training at the scene level.
Overall, this yields a curated dataset of nearly 100K videos with aligned visual, textual, and metric 3D annotations, supporting viewpoint-driven and spatially-grounded long-horizon video generation.

\vspace{-0.2cm}
\paragraph{Baselines}
For controlled comparison, the causal baselines (Diffusion Forcing\textsuperscript{\dag}~\citep{chen2024diffusion}, Self Forcing\textsuperscript{\dag}~\citep{huang2025self}) are \emph{re-implemented} by us under identical settings as \name{}: same Wan2.1-T2V-1.3B base model, training corpus, Pl\"ucker camera conditioning, optimizer, and total compute.
Concretely, Diffusion Forcing\textsuperscript{\dag} corresponds to our Stage~II checkpoint (causal SFT before distillation), Self Forcing\textsuperscript{\dag} corresponds to our Stage~III without the geometry branch (appearance-only DMD distillation), and \name{} denotes the full Stage~III with Self Geometry Forcing.
Tables~\ref{tab:vbench} and \ref{tab:control_consistency} therefore double as a stage-wise comparison: DF\textsuperscript{\dag}~$\to$~SF\textsuperscript{\dag} isolates the contribution of distillation, while SF\textsuperscript{\dag}~$\to$~\name{} isolates the contribution of the geometry branch and Self Geometry Forcing.
The spatially-aware bidirectional baselines, Aether~\citep{team2025aether}, Voyager~\citep{huang2025voyager}, and Uni3C~\citep{cao2025uni3c}, use their official checkpoints.

\vspace{-0.3cm}
\subsection{Visual Fidelity Evaluation}

\paragraph{Setting}
We evaluate the visual fidelity of \name{} on VBench~\citep{huang2024vbench} against strong baselines, including spatially-aware bidirectional methods: Aether~\citep{team2025aether}, Voyager~\citep{huang2025voyager}, and Uni3C~\citep{cao2025uni3c}, as well as causal methods enhanced with camera conditioning, Diffusion Forcing~\citep{chen2024diffusion} and Self Forcing~\citep{huang2025self}.
These bidirectional methods are trained on $41$, $49$, and $81$ frames, respectively, while causal methods, including ours, are trained on $81$ frames.
For fair comparison, all methods are provided with identical viewpoint trajectories, text prompts, and the same first-frame image.
Evaluations are conducted under three horizons: short (maintaining the training length), medium ($201$ frames), and long ($405$ frames).

\vspace{-0.3cm}
\paragraph{Comparison}
Quantitative results are reported in Table~\ref{tab:vbench}, with qualitative visualizations in Figure~\ref{fig:comparison}.
Bidirectional methods all fail to scale beyond training horizons: their generation length is inflexible, and memory usage grows rapidly with sequence length, causing severe degradation or out-of-memory error (OOM).
In contrast, causal methods support long-horizon inference via KV caching, but Diffusion Forcing suffers from pronounced error accumulation, leading to quality degradation at mid and long lengths.
Equipping Self Forcing with the same causal inference strategy (Section~\ref{subsubsec:causal}) prevents catastrophic collapse, yet its generations still exhibit spatial inconsistency and viewpoint drift.
\name{} gains mainly in subject and background consistency, with the largest margin at $405$ frames, while the other dimensions stay close to Self Forcing\textsuperscript{\dag}.
Although spatial inconsistency and viewpoint drift are weakly reflected in VBench (Table~\ref{tab:vbench}), they are clearly revealed by controllability and consistency metrics (Table~\ref{tab:control_consistency}), and in the qualitative results (Figure~\ref{fig:comparison}).

\vspace{-0.3cm}
\subsection{Controllability Evaluation}

\paragraph{Setting}
Beyond visual metrics, we estimate per-frame camera poses from the generated videos with a feed-forward reconstruction model~\citep{lin2025depth} and compare them against the target trajectories using absolute translation error (ATE), relative translation error (RPE$_{\text{trans}}$), and relative rotation error (RPE$_{\text{rot}}$), with translation alignment to remove scale ambiguity.
At the training length and $201$ frames, we use Depth-Anything-3-GIANT as the evaluator, a different checkpoint from the Depth-Anything-3-LARGE that initializes the geometry branch.
At the long horizon of $405$ frames, we switch to VGGT~\citep{wang2025vggt}, which lies outside the Depth-Anything-3 family and is used nowhere in the training, memory, or rewards of \name{}, so the long-horizon gains cannot stem from a geometric prior shared by model and evaluator.

\vspace{-0.3cm}
\paragraph{Comparison}
Quantitative results are reported in Table~\ref{tab:control_consistency}, with visualizations in Figure~\ref{fig:comparison}.
Similar to visual fidelity, spatially-aware bidirectional methods follow the trajectory well on short clips, but they degrade sharply beyond their training length (e.g., the RPE$_{\text{rot}}$ of Aether jumps from $0.32$ to $4.00$ at $201$ frames) and run out of memory at $405$ frames.
Diffusion Forcing and Self Forcing, lacking explicit geometric constraints, already trail the best spatially-aware methods on short clips, and their errors grow quickly with the horizon.
\name{} achieves the lowest pose error among causal methods in every metric and horizon.
Against all methods, it stays competitive on short clips and takes the lead as the horizon grows: it is best in ATE and RPE$_{\text{rot}}$ at $201$ frames, and at $405$ frames it reduces ATE by $27\%$ and RPE$_{\text{rot}}$ by $44\%$ relative to Self Forcing\textsuperscript{\dag}.

\begin{table*}[t]
    \centering
    \caption{\textbf{Evaluation on Visual Fidelity} on VBench under short (training length), medium ($201$ frames), and long ($405$ frames) horizons. The \tighthl{first}{\ \textbf{best}\ }, \tighthl{second}{\ \underline{second-best}\ }, and \tighthl{third}{\ third-best\ } results are highlighted in each column.}
    \label{tab:vbench}
    \renewcommand\arraystretch{1.2}
    \resizebox{\textwidth}{!}{

    \begin{tabular}{l|c|ccc|ccc|ccc|ccc|ccc}
        \toprule

        & \multirow{2}{*}{\textbf{Causal?}}
        & \multicolumn{3}{c|}{\textbf{$\uparrow$ Background Cons.}}
        & \multicolumn{3}{c|}{\textbf{$\uparrow$ Subject Cons.}}
        & \multicolumn{3}{c|}{\textbf{$\uparrow$ Aesthetic Qual.}}
        & \multicolumn{3}{c|}{\textbf{$\uparrow$ Imaging Qual.}}
        & \multicolumn{3}{c}{\textbf{$\uparrow$ Motion Smooth.}} \\

        \cmidrule(lr){3-5} \cmidrule(lr){6-8} \cmidrule(lr){9-11} \cmidrule(lr){12-14} \cmidrule(lr){15-17}

        & & Short & Medium & Long & Short & Medium & Long & Short & Medium & Long & Short & Medium & Long & Short & Medium & Long \\

        \midrule

        Aether & \no
        & 94.13 & 79.47 & \texttt{OOM}
        & 91.24 & 56.47 & \texttt{OOM}
        & 52.02 & 29.54 & \texttt{OOM}
        & 56.30 & 36.15 & \texttt{OOM}
        & \cellcolor{first}\textbf{98.77} & \cellcolor{first}\textbf{98.94} & \texttt{OOM} \\

        Voyager & \no
        & 94.01 & 93.64 & \texttt{OOM}
        & \cellcolor{third}{92.88} & 90.10 & \texttt{OOM}
        & 51.21 & 50.26 & \texttt{OOM}
        & 61.44 & 61.22 & \texttt{OOM}
        & 98.37 & \cellcolor{second}\underline{98.78} & \texttt{OOM} \\

        Uni3C & \no
        & \cellcolor{third}{94.63} & \cellcolor{third}{93.73} & \texttt{OOM}
        & 92.84 & \cellcolor{third}{91.47} & \texttt{OOM}
        & \cellcolor{second}\underline{52.68} & \cellcolor{third}{51.87} & \texttt{OOM}
        & 67.37 & 65.95 & \texttt{OOM}
        & 98.03 & 97.95 & \texttt{OOM} \\

        Diffusion Forcing\textsuperscript{\dag} & \ye
        & 93.72 & 92.82 & \cellcolor{third}{90.87}
        & 91.55 & 89.39 & \cellcolor{third}{85.48}
        & 50.74 & 49.41 & \cellcolor{third}{45.97}
        & \cellcolor{third}{67.98} & \cellcolor{third}{66.18} & \cellcolor{third}{65.87}
        & 98.12 & 97.73 & \cellcolor{third}{97.90} \\

        Self Forcing\textsuperscript{\dag} & \ye
        & \cellcolor{first}\textbf{94.71} & \cellcolor{second}\underline{93.94} & \cellcolor{second}\underline{92.80}
        & \cellcolor{second}\underline{94.48} & \cellcolor{second}\underline{92.33} & \cellcolor{second}\underline{89.88}
        & \cellcolor{third}{52.64} & \cellcolor{first}\textbf{52.03} & \cellcolor{first}\textbf{51.37}
        & \cellcolor{second}\underline{72.93} & \cellcolor{second}\underline{72.39} & \cellcolor{first}\textbf{72.15}
        & \cellcolor{second}\underline{98.63} & \cellcolor{third}{98.77} & \cellcolor{first}\textbf{98.89} \\

        \rowcolor{mygray}\textbf{Ours} & \ye
        & \cellcolor{second}\underline{94.68} & \cellcolor{first}\textbf{94.45} & \cellcolor{first}\textbf{93.66}
        & \cellcolor{first}\textbf{94.97} & \cellcolor{first}\textbf{93.09} & \cellcolor{first}\textbf{92.73}
        & \cellcolor{first}\textbf{52.85} & \cellcolor{second}\underline{52.01} & \cellcolor{second}\underline{51.34}
        & \cellcolor{first}\textbf{73.01} & \cellcolor{first}\textbf{72.45} & \cellcolor{second}\underline{71.90}
        & \cellcolor{third}{98.47} & 98.76 & \cellcolor{second}\underline{98.55} \\

        \bottomrule
    \end{tabular}

    }
    \vspace{-0.2cm}
\end{table*}

\begin{table*}[t]
    \centering
    \caption{\textbf{Quantitative Evaluation on Controllability and Consistency} under short (training length), medium ($201$ frames), and long ($405$ frames) horizons.
    Camera poses are estimated by Depth-Anything-3-GIANT at the short and medium horizons, and by VGGT$^\ast$, outside the Depth-Anything-3 family, at the long horizon.
    Consistency uses revisit PSNR, SSIM, and LPIPS between two visits of the same viewpoint.
    The \tighthl{first}{\ \textbf{best}\ }, \tighthl{second}{\ \underline{second-best}\ }, and \tighthl{third}{\ third-best\ } results are highlighted.}
    \label{tab:control_consistency}
    \renewcommand\arraystretch{1.2}
    \resizebox{\textwidth}{!}{

    \begin{tabular}{l|ccc|ccc|ccc|ccc|ccc|ccc}
        \toprule

        & \multicolumn{9}{c|}{\textbf{Controllability}}
        & \multicolumn{9}{c}{\textbf{Consistency (Revisit)}} \\

        \cmidrule(lr){2-10} \cmidrule(lr){11-19}

        & \multicolumn{3}{c|}{\textbf{$\downarrow$ ATE}}
        & \multicolumn{3}{c|}{\textbf{$\downarrow$ RPE$_{\text{trans}}$}}
        & \multicolumn{3}{c|}{\textbf{$\downarrow$ RPE$_{\text{rot}}$}}
        & \multicolumn{3}{c|}{\textbf{$\uparrow$ PSNR}}
        & \multicolumn{3}{c|}{\textbf{$\uparrow$ SSIM}}
        & \multicolumn{3}{c}{\textbf{$\downarrow$ LPIPS}} \\

        \cmidrule(lr){2-4} \cmidrule(lr){5-7} \cmidrule(lr){8-10} \cmidrule(lr){11-13} \cmidrule(lr){14-16} \cmidrule(lr){17-19}

        & Short & Medium & Long$^\ast$ & Short & Medium & Long$^\ast$ & Short & Medium & Long$^\ast$
        & Short & Medium & Long & Short & Medium & Long & Short & Medium & Long \\

        \midrule

        Aether
        & \cellcolor{first}\textbf{0.0651} & 0.1437 & \texttt{OOM}
        & 0.0062 & 0.0052 & \texttt{OOM}
        & 0.3232 & 3.9987 & \texttt{OOM}
        & \cellcolor{third}{15.05} & 11.46 & \texttt{OOM}
        & \cellcolor{third}{0.5042} & \cellcolor{third}{0.4831} & \texttt{OOM}
        & 0.4914 & 0.7282 & \texttt{OOM} \\

        Voyager
        & \cellcolor{second}\underline{0.0692} & \cellcolor{second}\underline{0.1317} & \texttt{OOM}
        & 0.0061 & \cellcolor{first}\textbf{0.0049} & \texttt{OOM}
        & 0.3076 & 0.3535 & \texttt{OOM}
        & 12.57 & 10.91 & \texttt{OOM}
        & 0.4153 & 0.2730 & \texttt{OOM}
        & 0.5634 & 0.6759 & \texttt{OOM} \\

        Uni3C
        & 0.1050 & \cellcolor{third}{0.1413} & \texttt{OOM}
        & \cellcolor{second}\underline{0.0056} & \cellcolor{third}{0.0051} & \texttt{OOM}
        & \cellcolor{first}\textbf{0.2323} & \cellcolor{second}\underline{0.2386} & \texttt{OOM}
        & \cellcolor{second}\underline{15.15} & \cellcolor{second}\underline{14.64} & \texttt{OOM}
        & \cellcolor{second}\underline{0.5456} & \cellcolor{second}\underline{0.5061} & \texttt{OOM}
        & \cellcolor{second}\underline{0.3773} & \cellcolor{second}\underline{0.4360} & \texttt{OOM} \\

        Diffusion Forcing\textsuperscript{\dag}
        & 0.1052 & 0.1421 & \cellcolor{third}{0.2617}
        & \cellcolor{third}{0.0057} & \cellcolor{third}{0.0051} & \cellcolor{third}{0.0063}
        & 0.2656 & 1.0044 & \cellcolor{third}{2.4130}
        & 14.69 & \cellcolor{third}{13.29} & \cellcolor{second}\underline{12.05}
        & 0.4442 & 0.4012 & \cellcolor{second}\underline{0.3695}
        & \cellcolor{third}{0.4487} & \cellcolor{third}{0.5062} & \cellcolor{second}\underline{0.5648} \\

        Self Forcing\textsuperscript{\dag}
        & 0.1054 & 0.1432 & \cellcolor{second}\underline{0.1904}
        & 0.0058 & 0.0054 & \cellcolor{second}\underline{0.0053}
        & \cellcolor{third}{0.2558} & \cellcolor{third}{0.3361} & \cellcolor{second}\underline{0.4817}
        & 11.46 & 11.00 & \cellcolor{third}{10.62}
        & 0.3355 & 0.3102 & \cellcolor{third}{0.2884}
        & 0.5821 & 0.6146 & \cellcolor{third}{0.6533} \\

        \rowcolor{mygray}\textbf{Ours}
        & \cellcolor{third}{0.0711} & \cellcolor{first}\textbf{0.1150} & \cellcolor{first}\textbf{0.1385}
        & \cellcolor{first}\textbf{0.0055} & \cellcolor{second}\underline{0.0050} & \cellcolor{first}\textbf{0.0048}
        & \cellcolor{second}\underline{0.2405} & \cellcolor{first}\textbf{0.2333} & \cellcolor{first}\textbf{0.2691}
        & \cellcolor{first}\textbf{16.14} & \cellcolor{first}\textbf{14.68} & \cellcolor{first}\textbf{14.02}
        & \cellcolor{first}\textbf{0.5704} & \cellcolor{first}\textbf{0.5137} & \cellcolor{first}\textbf{0.4871}
        & \cellcolor{first}\textbf{0.3395} & \cellcolor{first}\textbf{0.4333} & \cellcolor{first}\textbf{0.4522} \\

        \bottomrule
    \end{tabular}

    }
    \vspace{-0.2cm}
\end{table*}

\begin{table*}[t]
    \centering
    \caption{\textbf{Ablation Study of Design Choices} evaluated at two horizons of $81$ and $201$ frames. \textbf{Best} and \underline{second-best} results within each component group are highlighted in bold and underline.}
    \label{tab:ablation}
    \renewcommand\arraystretch{1.2}
    \resizebox{\textwidth}{!}{

    \begin{tabular}{l|cc|cc|cc|cc|cc|cc}
        \toprule

        & \multicolumn{2}{c|}{\textbf{$\uparrow$ Aesthetic Qual.}}
        & \multicolumn{2}{c|}{\textbf{$\uparrow$ Background Cons.}}
        & \multicolumn{2}{c|}{\textbf{$\downarrow$ ATE}}
        & \multicolumn{2}{c|}{\textbf{$\downarrow$ RPE$_{\text{trans}}$}}
        & \multicolumn{2}{c|}{\textbf{$\downarrow$ RPE$_{\text{rot}}$}}
        & \multicolumn{2}{c}{\textbf{$\uparrow$ PSNR}} \\

        \cmidrule(lr){2-3} \cmidrule(lr){4-5} \cmidrule(lr){6-7} \cmidrule(lr){8-9} \cmidrule(lr){10-11} \cmidrule(lr){12-13}

        & 81 & 201 & 81 & 201 & 81 & 201 & 81 & 201 & 81 & 201 & 81 & 201 \\

        \midrule

        \textit{Dual Branch} & & & & & & & & & & & & \\
        w/o geometry branch
        & \underline{52.64} & \textbf{52.03}
        & \textbf{94.71} & \underline{93.94}
        & 0.1054 & \underline{0.1432}
        & 0.0058 & 0.0054
        & 0.2558 & 0.3361
        & 11.46 & 11.00 \\
        w/o geometric priors
        & 52.46 & 51.95
        & 93.40 & 92.31
        & \underline{0.0988} & 0.1441
        & \underline{0.0056} & \underline{0.0053}
        & \underline{0.2511} & \underline{0.3016}
        & \underline{15.84} & \underline{14.64} \\
        \rowcolor{mygray}\textbf{Ours}
        & \textbf{52.85} & \underline{52.01}
        & \underline{94.68} & \textbf{94.45}
        & \textbf{0.0711} & \textbf{0.1150}
        & \textbf{0.0055} & \textbf{0.0050}
        & \textbf{0.2405} & \textbf{0.2333}
        & \textbf{16.14} & \textbf{14.68} \\

        \midrule

        \textit{Sink and Re-RoPE} & & & & & & & & & & & & \\
        w/o sink
        & \underline{52.88} & 46.83
        & \underline{94.73} & 90.35
        & \underline{0.0710} & 0.1347
        & 0.0057 & 0.0055
        & \textbf{0.2402} & 0.3193
        & 15.40 & 10.22 \\
        w/o re-RoPE
        & \textbf{52.96} & \underline{49.38}
        & \textbf{94.74} & \underline{91.35}
        & \textbf{0.0705} & \underline{0.1244}
        & \textbf{0.0054} & \underline{0.0052}
        & 0.2410 & \underline{0.2485}
        & \underline{15.87} & \underline{14.03} \\
        \rowcolor{mygray}\textbf{Ours}
        & 52.85 & \textbf{52.01}
        & 94.68 & \textbf{94.45}
        & 0.0711 & \textbf{0.1150}
        & \underline{0.0055} & \textbf{0.0050}
        & \underline{0.2405} & \textbf{0.2333}
        & \textbf{16.14} & \textbf{14.68} \\

        \midrule

        \textit{Persistent Spatial Memory} & & & & & & & & & & & & \\
        w/o memory
        & \textbf{52.88} & \textbf{52.85}
        & 94.66 & 92.90
        & 0.0799 & \textbf{0.1149}
        & 0.0055 & 0.0051
        & 0.2444 & 0.2369
        & 11.04 & 10.83 \\
        \rowcolor{mygray}\textbf{Ours}
        & 52.85 & 52.01
        & \textbf{94.68} & \textbf{94.45}
        & \textbf{0.0711} & 0.1150
        & 0.0055 & \textbf{0.0050}
        & \textbf{0.2405} & \textbf{0.2333}
        & \textbf{16.14} & \textbf{14.68} \\

        \midrule

        \textit{Geometric Rewards} & & & & & & & & & & & & \\
        w/o $r^s_{\text{cam}}$
        & \underline{52.87} & 52.00
        & \underline{94.62} & \underline{94.39}
        & 0.0813 & 0.1399
        & \underline{0.0056} & 0.0058
        & 0.2486 & \underline{0.2356}
        & \underline{16.08} & \underline{14.47} \\
        w/o $r^{s\rightarrow s'}_{\text{cross}}$
        & \textbf{52.94} & \textbf{52.04}
        & 94.21 & 94.18
        & \underline{0.0804} & \underline{0.1347}
        & \underline{0.0056} & \underline{0.0054}
        & \underline{0.2462} & 0.2361
        & 16.06 & 13.62 \\
        \rowcolor{mygray}\textbf{Ours}
        & 52.85 & \underline{52.01}
        & \textbf{94.68} & \textbf{94.45}
        & \textbf{0.0711} & \textbf{0.1150}
        & \textbf{0.0055} & \textbf{0.0050}
        & \textbf{0.2405} & \textbf{0.2333}
        & \textbf{16.14} & \textbf{14.68} \\

        \bottomrule
    \end{tabular}

    }
    \vspace{-0.2cm}
\end{table*}

\begin{table*}[t]
    \centering
    \begin{minipage}{0.56\textwidth}
        \centering
        \caption{\textbf{In-network versus External Geometry} at $405$ frames, with poses estimated by VGGT. Latency denotes the per-chunk cost of obtaining geometry.}
        \label{tab:external}
        \renewcommand\arraystretch{1.2}
        \resizebox{\textwidth}{!}{

        \begin{tabular}{l|c|ccc}
            \toprule

            & \textbf{$\downarrow$ Latency}
            & \textbf{$\downarrow$ ATE}
            & \textbf{$\downarrow$ RPE$_{\text{rot}}$}
            & \textbf{$\uparrow$ PSNR} \\

            \midrule

            Self Forcing\textsuperscript{\dag} (no geometry)
            & 0\,ms & 0.1904 & 0.4817 & 10.62 \\

            Ours w/ External DA3 Memory
            & 214\,ms & 0.1663 & 0.3852 & 12.38 \\

            \rowcolor{mygray}\textbf{Ours} (in-network geometry)
            & \textbf{60\,ms} & \textbf{0.1385} & \textbf{0.2691} & \textbf{14.02} \\

            \bottomrule
        \end{tabular}

        }
    \end{minipage}
    \hfill
    \begin{minipage}{0.40\textwidth}
        \centering
        \caption{\textbf{Inference Efficiency} on a single H20 at $288\!\times\!512$, with peak GPU memory measured at $405$ frames.}
        \label{tab:efficiency}
        \renewcommand\arraystretch{1.2}
        \resizebox{\textwidth}{!}{

        \begin{tabular}{l|c|cc}
            \toprule

            & \textbf{Steps}
            & \textbf{$\uparrow$ FPS}
            & \textbf{$\downarrow$ Memory} \\

            \midrule

            Diffusion Forcing\textsuperscript{\dag}
            & 50 & 1.4 & 19.4\,GB \\

            Self Forcing\textsuperscript{\dag}
            & 4 & 16.8 & 19.4\,GB \\

            \rowcolor{mygray}\textbf{Ours}
            & 4 & 15.1 & 23.7\,GB \\

            \bottomrule
        \end{tabular}

        }
    \end{minipage}
    \vspace{-0.2cm}
\end{table*}

\vspace{-0.2cm}
\subsection{Consistency Evaluation}

\paragraph{Setting}
To assess long-term consistency under dynamic camera motion, we evaluate all methods using cycle camera trajectories, where the camera revisits previously observed viewpoints.
Ideally, long-horizon generation should preserve both scene geometry and appearance, such that revisited frames match their first visits up to minor stochastic variations.
We compare each revisited frame with the frame generated earlier at the same viewpoint, and report \emph{revisit} PSNR, SSIM, and LPIPS~\citep{zhang2018unreasonable}.
This setting is particularly challenging for causal generation, as small geometric or appearance errors accumulated over time can cause irreversible drift, preventing accurate recovery.
Evaluations are conducted at the training length, $201$, and $405$ frames.

\vspace{-0.3cm}
\paragraph{Comparison}
Results are summarized in Table~\ref{tab:control_consistency}, with qualitative examples in Figure~\ref{fig:comparison}.
For bidirectional methods, reconstructing the first and last frames is relatively easy on short clips, since the full sequence is generated jointly and enhanced with spatial awareness, so they exhibit strong consistency unless generation collapses.
In contrast, causal methods rely on sliding-window attention at inference time.
Despite sink mechanisms, they lack global memory beyond the window, making it difficult to maintain long-term consistency, especially for content outside the context window.
Our method addresses this limitation by maintaining a self-generated persistent spatial memory that is continuously updated online and records previously generated content in 3D space, complementing local windowed information.
By conditioning generation on this persistent memory and enforcing self-verified geometric rewards, the model preserves a coherent global scene representation throughout long rollouts, enabling accurate recovery of previously observed views.
\name{} ranks first in all three metrics at every horizon, with the margin persisting at $405$ frames.

\vspace{-0.2cm}
\subsection{Ablation and Analysis}\label{subsec:ablation}
Extensive ablation studies are conducted to analyze the contribution of each component in \name{}.
Quantitative results are reported in Table~\ref{tab:ablation}.

\vspace{-0.2cm}
\paragraph{Dual Branch (Section~\ref{subsubsec:dual})}
We first ablate the geometry branch, which collapses all geometry-grounded designs and reduces the model to a standard causal DiT with Self Forcing, resulting in pronounced viewpoint drift and spatial inconsistency.
Moreover, training the geometry branch from scratch, without geometric priors, leads to slow convergence and inferior performance under the same training budget.
These results jointly confirm that both DA3's pretrained 3D priors and the dual-branch architectural separation are necessary, and neither is sufficient on its own.

\vspace{-0.2cm}
\paragraph{Sink and Re-RoPE (Section~\ref{subsubsec:causal})}
We validate the frame sink and re-RoPE strategy by reverting to standard positional encoding and attention mechanisms.
Without these adaptations, the model exhibits reduced extrapolation performance and degraded attention alignment in long sequences.
The degradation is most pronounced past the original training horizon, where untrained positional indices push the attention pattern out-of-distribution and the absence of a stable global anchor leaves the model without a reliable canonical reference.

\vspace{-0.2cm}
\paragraph{Persistent Spatial Memory (Section~\ref{subsubsec:memory})}
To assess the role of persistent spatial memory, we disable memory updates during self-rollouts.
This variant shows severe forgetting of previously observed scene regions, especially under cyclic camera trajectories.
The gap is largest on cyclic trajectories, indicating that the memory specifically addresses long-range identity preservation rather than local temporal smoothness.

\vspace{-0.2cm}
\paragraph{Geometric Rewards (Section~\ref{subsubsec:reward})}
We further ablate each self-verified geometric reward during post-training.
Removing either reward leaves visual quality nearly unchanged but raises ATE at both horizons, and removing $r_{\text{cross}}$ also lowers revisit PSNR at $201$ frames.
This validates both rewards as complementary internal feedback for viewpoint accuracy and cross-view consistency.

\vspace{-0.2cm}
\paragraph{In-network versus External Geometry}
A natural alternative is to build the same memory from an off-the-shelf estimator.
Ours w/ External DA3 Memory keeps everything else unchanged and replaces the geometry branch with a frozen Depth-Anything-3 applied to decoded RGB frames.
As shown in Table~\ref{tab:external}, it recovers part of the gain over Self Forcing\textsuperscript{\dag}, yet \name{} further reduces ATE by $17\%$ and RPE$_{\text{rot}}$ by $30\%$ at $3.6\times$ lower per-chunk cost.
Beyond speed, the shared trunk and frame sink keep all chunks in one coordinate frame and scale, whereas per-chunk external estimates must be registered to the memory and accumulate errors.
In-network geometry also lets the rewards be optimized without backpropagating through the VAE decoder and an external estimator.

\vspace{-0.2cm}
\paragraph{Inference Efficiency}
As reported in Table~\ref{tab:efficiency}, \name{} streams at $15.1$ FPS on a single H20, an order of magnitude faster than Diffusion Forcing\textsuperscript{\dag}.
Compared with Self Forcing\textsuperscript{\dag}, explicit geometry and persistent memory cost only $10\%$ of the throughput and $4.3$\,GB of peak memory, while the external alternative drops to $12.7$ FPS.

\vspace{-0.1cm}
\section{Conclusion}\label{sec:conclu}
\vspace{-0.1cm}

We present \textbf{\name{}}, a \textbf{spatially-grounded causal diffusion framework} for long-horizon and controllable video generation.
By disentangling appearance and geometry in a dual-branch auto-regressive architecture, \name{} enables explicit spatial reasoning and streaming extrapolation under a fixed-size context.
With this design, we further introduce \textbf{Self Geometry Forcing}, which generalizes the Self Forcing paradigm from visual alignment to geometry-aware distillation.
With persistent spatial memory and self-verified geometric rewards, it mitigates viewpoint drift and spatial inconsistency during long-horizon rollouts.
Overall, \name{} suggests that explicit geometry can serve as a critical internal signal for stabilizing causal video generation, paving a promising path toward scalable and physically grounded world modeling.
Limitations and future work are discussed in Appendix~\ref{apx:limit}.

\section*{Acknowledgment}
This work was supported by the Peking University Education Foundation (No. 050621\_001).

\bibliographystyle{unsrt}
\bibliography{references}

\clearpage
\appendix
\raggedbottom
\section{Training Details}\label{apx:training}
As illustrated in Figure~\ref{fig:training}, the training of \name{} consists of three stages:
(1) \textbf{viewpoint-driven supervised fine-tuning},
(2) \textbf{spatially-grounded causal supervised fine-tuning}, and
(3) \textbf{geometry-aware post-training}.
The first two stages rely on labeled videos with captions and calibrated camera intrinsics and extrinsics, and are therefore conducted via supervised fine-tuning (SFT).
In contrast, the final stage is self-supervised, where the model is optimized from its own rollouts without requiring external annotations.
We detail the training objective of each stage below for reproducibility.

\subsection{Stage I: Viewpoint-driven SFT}
We initialize from a bidirectional text-to-video diffusion model, i.e., Wan2.1-T2V-1.3B~\citep{wan2025wan}, and aim to enable explicit and accurate viewpoint controllability.
Given a noisy video latent
$\mathbf{X}_t \coloneqq (1-t)\cdot \mathbf{X}_0 + t\cdot \boldsymbol{\epsilon}$,
a text prompt $\mathbf{T}$, and a camera trajectory $\mathbf{C}$, the diffusion transformer (DiT) $v_\theta(\cdot)$ is trained using the standard flow-matching objective~\citep{liu2023flow,lipman2023flow}:
\begin{equation}
\mathcal{L}_{\text{diffusion}}(\theta)
\coloneqq
\omega(t)\cdot
\| v_\theta(\mathbf{X}_t, t, \mathbf{C}, \mathbf{T})
- (\boldsymbol{\epsilon} - \mathbf{X}_0) \|_2^2,
\label{equ:diff_loss}
\end{equation}
where $t \in [0,1]$ denotes the noise level, and
$\boldsymbol{\epsilon} \sim \mathcal{N}(\mathbf{0}, \mathbf{I})$ is standard Gaussian noise.
Text prompts are encoded using a pretrained text encoder~\citep{chung2023unimax} and injected into the DiT via cross-attention.
Viewpoint trajectories are represented using Pl\"ucker embeddings~\citep{sitzmann2021light} of camera rays, and linearly projected to match the spatial resolution and channel dimension of video latents.
The resulting camera embeddings are added directly to the latent tokens after the DiT patch embedding layer.
Since video latents are temporally compressed by a 3D VAE~\citep{wan2025wan}, we subsample camera parameters according to the VAE temporal downsampling ratio ($4$ in this work), ensuring temporal alignment between the camera trajectory $\mathbf{C}$ and the latent sequence.

After this stage, the model supports camera control for both static and dynamic scenes in a text-to-video setting, and serves as the base model for Stage~II and the bidirectional teacher in Stage~III.

\subsection{Stage II: Spatially-grounded Causal SFT}
Starting from the viewpoint-driven model obtained in Stage~I, we further convert the model into a causal and auto-regressive formulation to support streaming and explorable video generation with flexible inference length.
As described in Section~\ref{subsubsec:causal}, we enforce chunk-wise causal attention during training, such that future content is predicted solely based on past observations within a fixed-size context window.
The training objective follows the standard flow-matching formulation, augmented with a causal attention mask $\mathbf{M}$ and the Diffusion Forcing noising strategy~\citep{chen2024diffusion,song2025history}, which injects random noise levels across different causal states $s$:
\begin{equation}
    \mathcal{L}_{\text{causal-diffusion}}(\theta)
    \coloneqq
    \omega(t)\cdot
    \big\|
    v_\theta(\mathbf{X}^s_t, t, \mathbf{C}^s, \mathbf{T}^s, \mathbf{M})
    - (\boldsymbol{\epsilon} - \mathbf{X}^s_0)
    \big\|_2^2 .
\end{equation}

The causal mask $\mathbf{M}$ restricts information flow across tokens in a chunk-wise auto-regressive manner:
\begin{equation}
    \mathbf{M}_{ij} =
    \begin{cases}
    1, & \text{if } j \le R,\\
    1, & \text{if } \left\lfloor \frac{j}{K} \right\rfloor \le \left\lfloor \frac{i}{K} \right\rfloor \ \text{and}\ |i - j| \le W,\\
    0, & \text{otherwise}.
    \end{cases}
\end{equation}
Here, $i$ and $j$ index the query and key frames in the attention operation.
$R$ denotes the number of frame sinks that are globally visible to all positions to stabilize long-context attention.
$K$ specifies the chunk size, enforcing auto-regressive generation at the chunk level, while $W$ defines a local sliding window that permits limited short-range attention across adjacent chunks.
Together, this design balances strict causality, temporal coherence, and computational efficiency.

To further ground causal generation in explicit 3D structure, we equip the causal diffusion backbone with a geometry branch.
The original diffusion transformer is referred to as the appearance branch with parameters $\theta$, while the geometry branch with parameters $\phi$ is initialized from a pretrained feed-forward visual reconstruction model~\citep{lin2025depth}.
As detailed in Section~\ref{subsubsec:dual}, both branches operate on shared latent representations and interact via lightweight learnable adapters with parameters $\xi$, enabling joint appearance generation and geometry prediction.
The overall objective of this stage is:
\begin{align}
    \mathcal{L}_{\text{dual-branch}}(\theta,\phi,\xi)
    &\coloneqq
    \mathcal{L}_{\text{causal-diffusion}}(\theta,\phi,\xi)
    + \mathcal{L}_{\text{recon}}(\theta,\phi,\xi),\\
    \mathcal{L}_{\text{recon}}
    &\coloneqq
    \mathcal{L}_{\text{depth}} + \mathcal{L}_{\text{camera}} .
\end{align}

The depth supervision term is a confidence-weighted, per-pixel loss combining absolute and gradient-domain agreement, with a single confidence regularizer:
\begin{align}
    \mathcal{L}_{\text{depth}}
    \coloneqq
    \big\langle \boldsymbol{\alpha}\odot \big|h_{\text{depth}}(\hat{\mathbf{Z}}_0^s)-D_{\text{gt}}\big| \big\rangle
    + \big\langle \boldsymbol{\alpha}\odot \big|\nabla h_{\text{depth}}(\hat{\mathbf{Z}}_0^s)-\nabla D_{\text{gt}}\big| \big\rangle
    - \lambda_{\boldsymbol{\alpha}}\cdot \big\langle \log(\boldsymbol{\alpha}) \big\rangle ,
\end{align}
where $h_{\text{depth}}(\cdot)$ predicts a per-pixel depth map together with a self-estimated confidence map $\boldsymbol{\alpha}$ from the denoised geometry latents $\hat{\mathbf{Z}}_0^s$, $D_{\text{gt}}$ denotes the ground-truth depth, $\odot$ denotes the element-wise product, and $\langle\cdot\rangle$ averages over spatial pixels.
The first two terms drive depth and gradient agreement weighted per pixel by confidence, the regularizer with weight $\lambda_{\boldsymbol{\alpha}}$ prevents the model from collapsing $\boldsymbol{\alpha}$ to zero, and gradient-level supervision improves boundary alignment.

In addition, camera supervision enforces accurate viewpoint estimation:
\begin{equation}
    \mathcal{L}_{\text{camera}}
    \coloneqq
    \|h_{\text{cam}}(\hat{\mathbf{Z}}_0^s)-\mathbf{C}_{\text{gt}}\|_2 ,
\end{equation}
where $h_{\text{cam}}(\cdot)$ regresses camera intrinsics and extrinsics from the same latent representation.
The ground-truth camera $\mathbf{C}_{\text{gt}}$ is parameterized by field of view $\mathbf{f}\in\mathbb{R}^2$, rotation quaternion $\mathbf{q}\in\mathbb{R}^4$, and translation $\mathbf{t}\in\mathbb{R}^3$.
Since video latents are temporally downsampled by the 3D VAE, the geometry branch does not perform temporal upsampling.
Accordingly, ground-truth depth maps and camera parameters are temporally subsampled to align with the latent sequence.
All parameters $\theta$, $\phi$, and $\xi$ are optimized jointly, except the depth and camera heads of the geometry branch, which stay frozen.

Through this stage, the model is transformed from a purely appearance-driven generator into a geometry-aware, causal video model that explicitly reasons about 3D structure while supporting efficient long-horizon inference.

\subsection{Stage III: Geometry-aware Post-training}
The final stage performs geometry-aware post-training based on the proposed Self Geometry Forcing as described in Section~\ref{subsec:forcing}.
Unlike the previous supervised stages, this stage requires no additional annotations and optimizes from its own rollouts.

We adopt the Self Forcing paradigm~\citep{huang2025self} where the causal dual-branch model acts as a student, while the bidirectional viewpoint-driven model obtained in Stage~I serves as a teacher.
Although the teacher is limited to short clips and lacks explicit geometry awareness, its bidirectional attention yields strong visual quality on short horizons, making it a reliable reference distribution.
This teacher thus regularizes post-training and prevents visual degradation when incorporating geometric rewards.
Following prior work~\citep{yin2024improved,yin2025causvid}, we employ Distribution Matching Distillation (DMD) to align the distribution of self-rollout samples generated by the student with that of the teacher.
The gradient of the DMD objective is defined as:
\begin{equation}
    \nabla\mathcal{L}_{\text{DMD}}(\theta,\phi,\xi)
    \coloneqq
    -\mathbb{E}_{\hat{\mathbf{X}}_0^{1:S},t}
    \left[
    \big(S_{\text{real}}(\hat{\mathbf{X}}_0^{1:S},t)
    - S_{\text{fake}}(\hat{\mathbf{X}}_0^{1:S},t)\big)
    \cdot
    \frac{\partial \hat{\mathbf{X}}_0^{1:S}}{\partial (\theta,\phi,\xi)}
    \right],
\end{equation}
where $\hat{\mathbf{X}}_0^{1:S}$ denotes videos generated online by the causal student model, $S_{\text{real}}$ is the score function estimated by the frozen bidirectional teacher,
and $S_{\text{fake}}$ is estimated by a score model trained on student rollouts.
This objective can be interpreted as minimizing the KL divergence $\mathbb{E}_t[D_{\mathrm{KL}}(p_t^{\text{gen}}\|p_t^{\text{teacher}})]$, thereby aligning the overall video distribution without annotations.

In parallel, the geometry branch produces self-verified rewards that explicitly measure geometric fidelity and controllability.
Specifically, the geometric reward is defined as:
\begin{equation}
    r_{\text{geo}}
    \coloneqq
    r_{\text{cam}} + \lambda\cdot r_{\text{cross}}^{s\rightarrow s'},
\end{equation}
where $r_{\text{cam}}$ penalizes deviations between predicted and conditioned camera parameters, and
$r_{\text{cross}}^{s\rightarrow s'}$ enforces reprojection consistency across viewpoints using the predicted 3D structure.
All reward signals are computed solely from the model's own predictions, without external supervision.
These geometric rewards provide fine-grained feedback on viewpoint compliance and long-horizon spatial consistency, which are not directly captured by visual-only distillation.

The final objective integrates distribution-level alignment and geometry-aware reinforcement:
\begin{equation}
    \mathcal{L}_{\text{post-train}}(\theta,\phi,\xi)
    \coloneqq
    \mathcal{L}_{\text{DMD}}(\theta,\phi,\xi)
    - \beta \cdot \mathbb{E}[r_{\text{geo}}],
\end{equation}
where $\beta$ balances visual realism preserved by DMD and geometric controllability reinforced by reward feedback learning~\citep{xu2023imagereward,liu2025improving}.
In practice, DMD stabilizes optimization and prevents visual collapse, while geometric rewards drive the model toward accurate viewpoint following and spatial consistency over long horizons.

Through this geometry-aware post-training, the causal video diffusion model acquires persistent spatial reasoning and robust long-horizon controllability, completing the transition from supervised geometry grounding to fully self-supervised geometric refinement.

\section{Implementation Details}\label{apx:compute}

\paragraph{Optimization}
All stages use AdamW with momentum coefficients $(0.9, 0.999)$ and weight decay $0.01$, a $500$-step linear warmup followed by a constant learning rate, and gradient accumulation to global batch sizes of $16$, $8$, and $8$ for Stages~I, II, and III.
The learning rate is $1\times10^{-5}$ for Stage~I, $1\times10^{-5}$ for Stage~II with $1\times10^{-4}$ for the newly added adapter, and $2\times10^{-6}$ for Stage~III with $4\times10^{-6}$ for the fake score model.
Inference uses $4$ denoising steps.

\vspace{-0.1cm}

\paragraph{Memory and Rewards}
The memory update (Section~\ref{subsubsec:memory}) uses a confidence threshold $\tau=0.6$ and a decay factor $\rho=0.98$, and the rendered point cloud is capped at $4$M points.
The reward weights are $\lambda=1.0$ in $r_{\text{geo}}$ and $\beta=1.0$ in $\mathcal{L}_{\text{post-train}}$, and the confidence regularizer weight is $\lambda_{\boldsymbol{\alpha}}=0.2$.

\vspace{-0.1cm}

\paragraph{Training}
All stages run on $8\!\times\!$NVIDIA H20 GPUs with BF16 mixed precision, the AdamW optimizer~\citep{loshchilov2017decoupled}, and gradient checkpointing~\citep{chen2016training}.
Wall-clock training time is approximately $20$ hours for Stage~I (viewpoint-driven SFT), $10$ hours for Stage~II (spatially-grounded causal SFT with the geometry branch attached), and $10$ hours for Stage~III (geometry-aware post-training with Self Geometry Forcing), totaling about $40$ hours of wall-clock time (about $320$ GPU-hours).
The methodologically new component, Stage~III, costs only $25\%$ of the total budget, comparable to a single-stage Self Forcing distillation under matched settings.

\vspace{-0.1cm}

\paragraph{Inference}
\name{} runs at $15.1$ FPS on a single H20 at $288\!\times\!512$ resolution under the chunk-causal sliding-window schedule, compared with $16.8$ FPS for the appearance-only Self Forcing\textsuperscript{\dag} variant (Table~\ref{tab:efficiency}).
The geometry branch adds about $60$\,ms per chunk, since it reads geometry directly from the video latents and shares the same KV cache with the appearance branch (sliding window of $9$ latent frames plus $3$ frame-sink latent frames, holding tokens for $12$ latent frames).
Per-chunk persistent-memory rendering and update add about $18$\,ms, dominated by point splatting onto the target view.
End-to-end peak GPU memory at $405$ frames is $23.7$\,GB, compared with $19.4$\,GB for Self Forcing\textsuperscript{\dag}.
The additional memory covers the weights and activations of the geometry branch, the persistent point cloud (capped at $4$M points after voxel binning), and the splatting buffers.

\section{Limitations and Future Work}\label{apx:limit}
Although the geometry branch provides explicit and physically interpretable signals, the predicted depth and camera parameters are still inferred from monocular diffusion latents, and thus may contain local inaccuracies or bias, particularly in textureless, reflective, or highly dynamic regions.
When such estimates are accumulated over time, small geometric errors can gradually propagate through persistent memory, leading to structural drift in extended rollouts.
Moreover, the generation process operates under partial observability, where only a subset of the scene is visible at each timestep.
While persistent spatial memory mitigates forgetting beyond the fixed context window, deciding what spatial information to retain, update, or discard remains heuristic, and better memory strategies may further improve robustness.
Finally, the geometry branch is only initialized from Depth-Anything-3, and alternative backbones such as VGGT remain to be explored.

Looking forward, several directions may help advance spatially-grounded long video generation.
Incorporating uncertainty-aware or probabilistic geometry representations could reduce error accumulation during long rollouts.
The persistent memory and cross-view reward currently target static scene structure, and extending them to dynamic or non-rigid scenes may require object-centric or motion-aware representations.
Beyond passive generation, integrating active perception or planning, where the model reasons about viewpoints to reduce uncertainty, could further bridge causal video generation and generative world modeling.
We hope this work could provide a step toward spatially consistent generative models and help clarify the challenges ahead.

\section{Broader Impacts}
This work presents a methodological advance in video generation and world modeling, aiming to improve the long-horizon controllability and spatial consistency.
The proposed approach has potential applications in areas such as simulation, robotics, virtual content creation, and scientific visualization.
As with existing video generation systems, there are also general risks related to misuse, including the generation of misleading or deceptive visual content.

The method does not introduce fundamentally new ethical concerns beyond those already associated with current video generative models, nor does it rely on sensitive personal data or target high-stakes decision-making scenarios.
We consider this work primarily as a research contribution, and future work may explore additional safeguards when deploying such systems in real-world applications.

\section{Additional Qualitative Results}\label{apx:vis}
We provide additional qualitative results in two complementary forms.
The frame strips collected in this section show six evenly spaced frames per clip.
Our project page (\url{https://chenguolin.github.io/projects/jag}) hosts the same clips played at the native frame rate, which is necessary to read off temporal coherence and viewpoint motion that static frames cannot convey.
Each gallery sample is presented as a triplet of (i) the generated video, (ii) per-frame depth predicted by the geometry branch, and (iii) the \emph{confidence-filtered point cloud} aggregated from the persistent spatial memory during streaming generation, in which points predicted with low confidence by the geometry branch are removed before rendering.
The confidence-filtered point clouds are rendered without per-scene optimization or post-processing, reflecting the geometry directly emitted by the model.
The side-by-side baseline comparison on identical viewpoint trajectories is reported in Figure~\ref{fig:comparison} of the main paper using reconstructed 3D structure as an unbiased common ground.
This section instead presents method-only behavior of \name{}, starting with a controlled study where a single text prompt is rolled out under four different camera trajectories, and followed by a broader gallery across diverse samples.

\paragraph{Same Prompt, Different Trajectories}
The figures below fix a single text prompt and roll out the model under four different camera trajectories, isolating the effect of viewpoint motion under fixed textual conditioning.
Each row is one trajectory rendered as six evenly-spaced RGB frames, and all four rows in a figure share the same prompt.
The four prompts are drawn at random from the prompt set used for our quantitative evaluation, and we therefore omit their verbatim text in the captions.

\begin{figure}[H]
\centering
\footnotesize
\begin{tabular}{@{}c@{}}
\includegraphics[width=\textwidth]{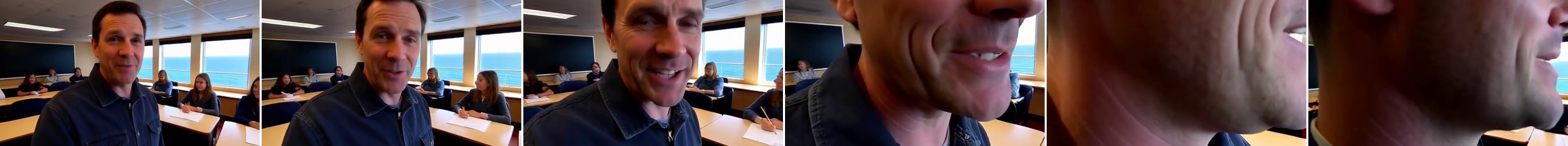} \\[2pt]
\includegraphics[width=\textwidth]{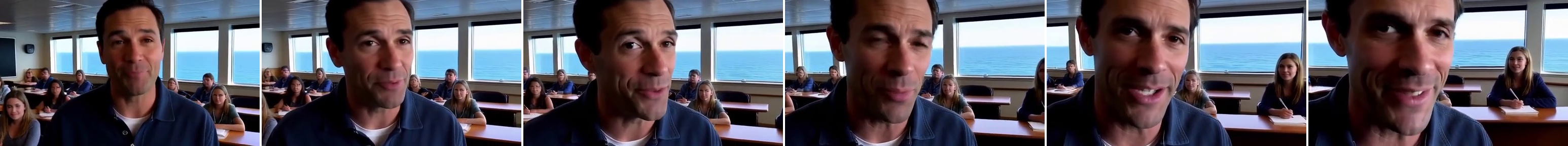} \\[2pt]
\includegraphics[width=\textwidth]{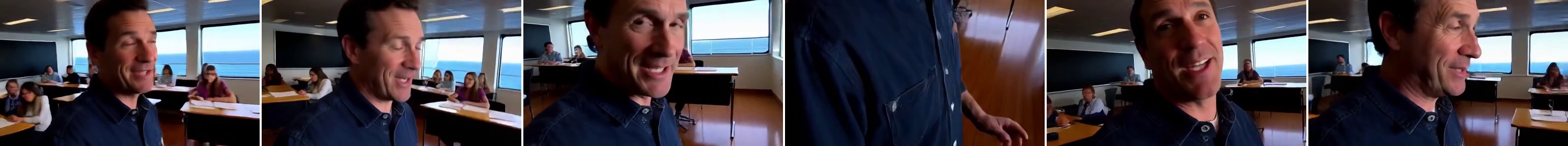} \\[2pt]
\includegraphics[width=\textwidth]{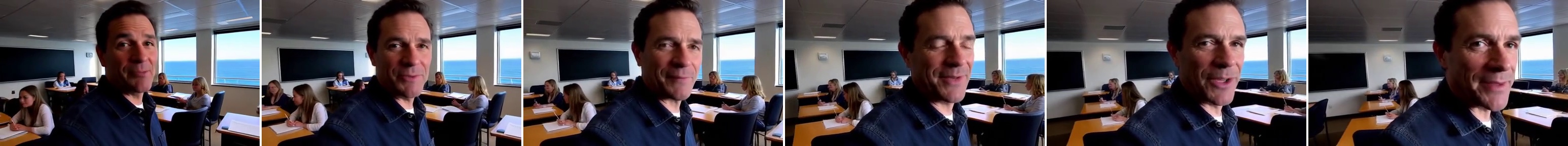}
\end{tabular}
\caption{\textbf{Same prompt, four camera trajectories (1).}}
\label{fig:supp_result_1}
\end{figure}

\begin{figure}[H]
\centering
\footnotesize
\begin{tabular}{@{}c@{}}
\includegraphics[width=\textwidth]{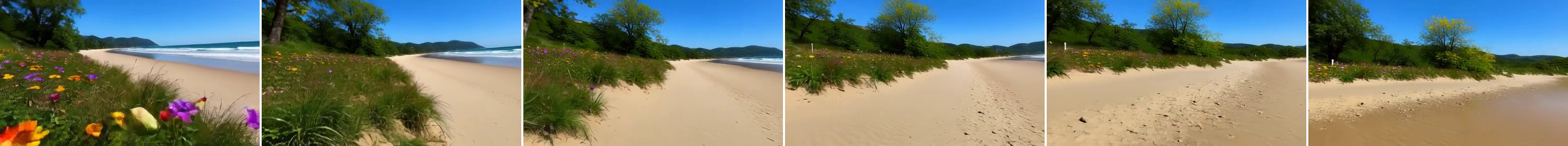} \\[2pt]
\includegraphics[width=\textwidth]{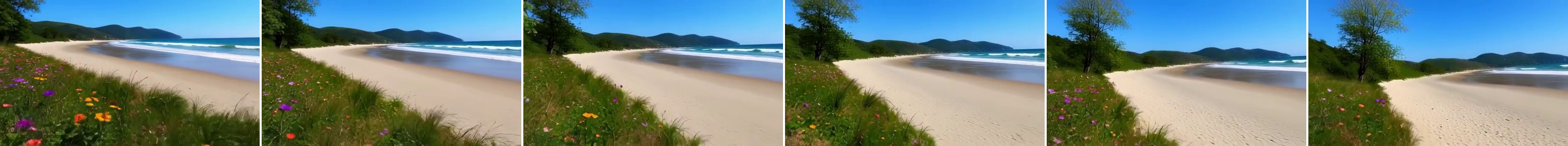} \\[2pt]
\includegraphics[width=\textwidth]{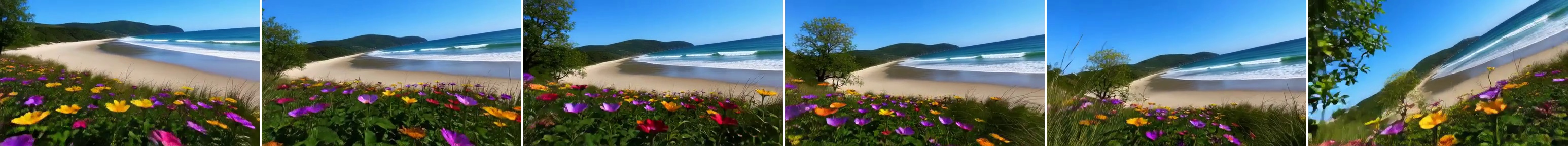} \\[2pt]
\includegraphics[width=\textwidth]{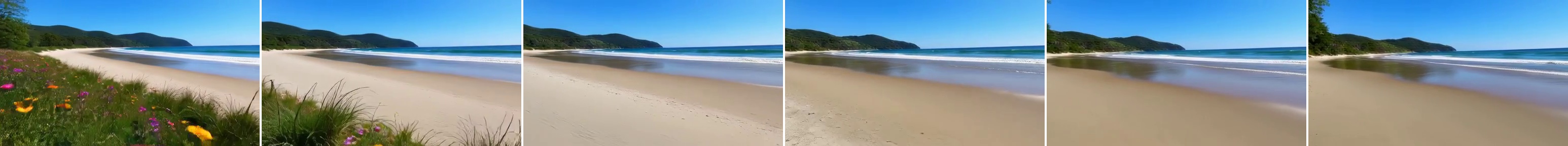}
\end{tabular}
\caption{\textbf{Same prompt, four camera trajectories (2).}}
\label{fig:supp_result_2}
\end{figure}

\begin{figure}[H]
\centering
\footnotesize
\begin{tabular}{@{}c@{}}
\includegraphics[width=\textwidth]{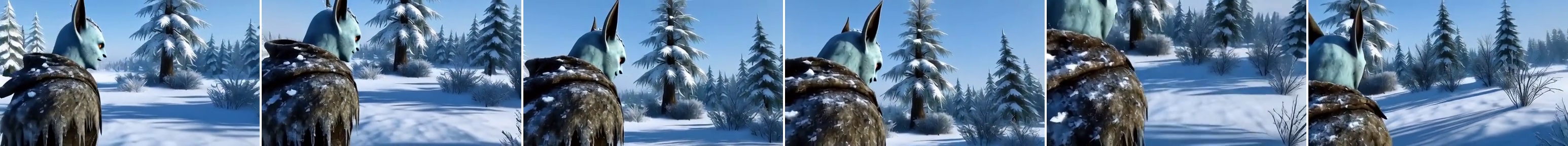} \\[2pt]
\includegraphics[width=\textwidth]{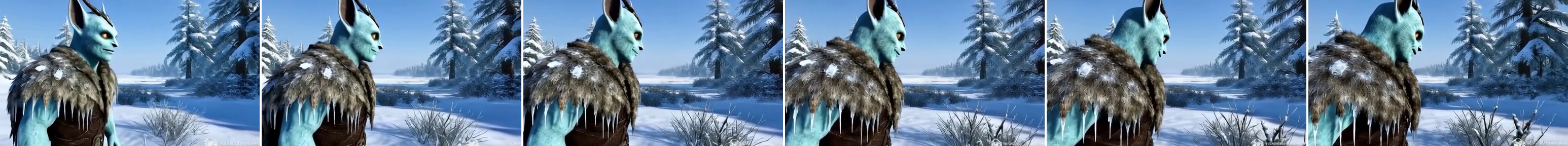} \\[2pt]
\includegraphics[width=\textwidth]{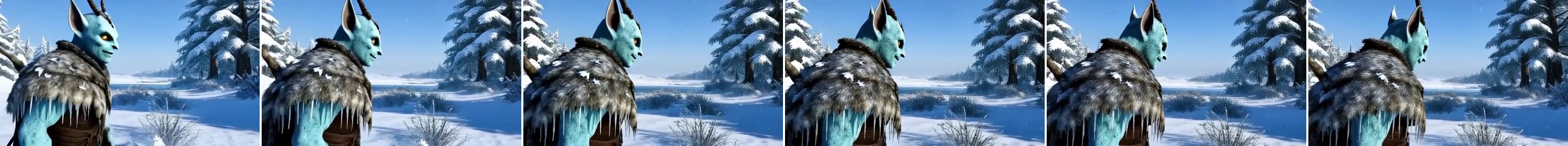} \\[2pt]
\includegraphics[width=\textwidth]{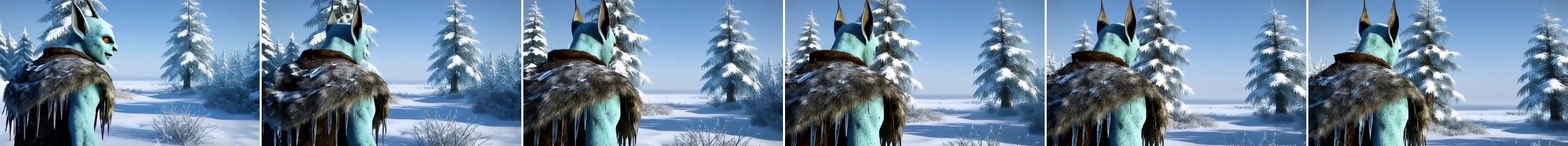}
\end{tabular}
\caption{\textbf{Same prompt, four camera trajectories (3).}}
\label{fig:supp_result_3}
\end{figure}

\begin{figure}[H]
\centering
\footnotesize
\begin{tabular}{@{}c@{}}
\includegraphics[width=\textwidth]{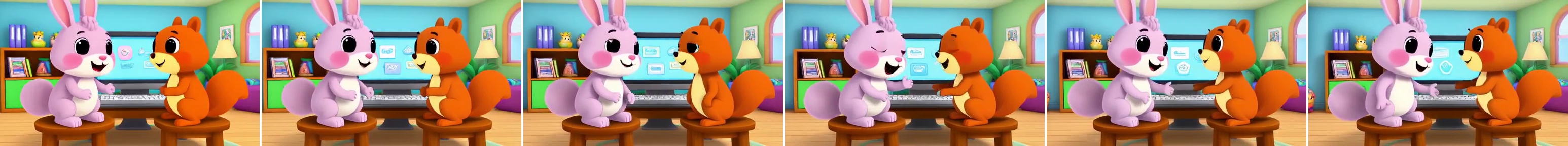} \\[2pt]
\includegraphics[width=\textwidth]{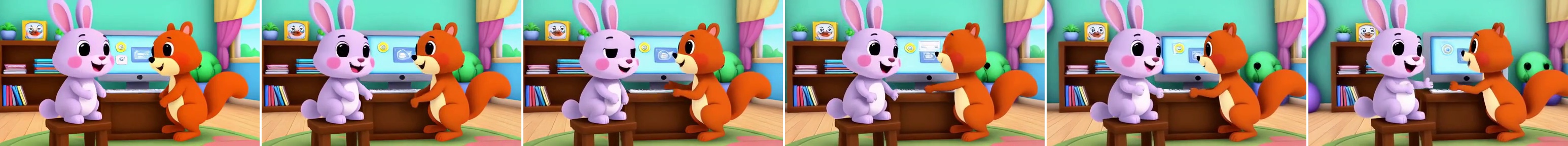} \\[2pt]
\includegraphics[width=\textwidth]{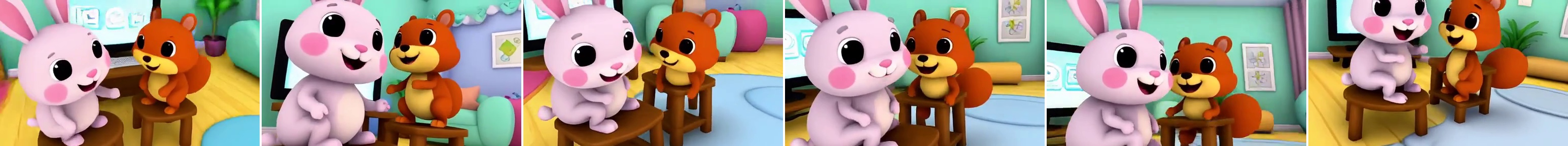} \\[2pt]
\includegraphics[width=\textwidth]{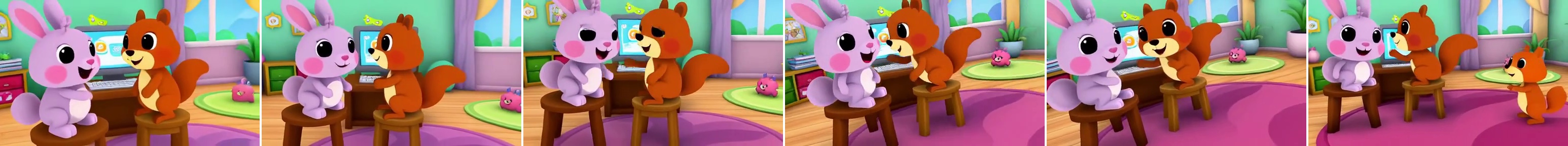}
\end{tabular}
\caption{\textbf{Same prompt, four camera trajectories (4).}}
\label{fig:supp_result_4}
\end{figure}

\vspace{0.2cm}

\paragraph{Gallery}
The figures below show six selected samples from the gallery on our project page, with rows giving the generated RGB video, the predicted depth, and the confidence-filtered point cloud.

\begin{figure}[H]
\centering
\footnotesize
\begin{tabular}{@{}c@{}}
\textbf{RGB} \\[0pt]
\includegraphics[width=\textwidth]{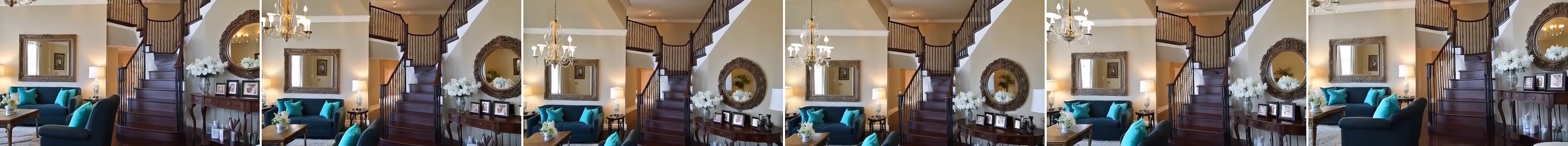} \\[2pt]
\textbf{Depth} \\[0pt]
\includegraphics[width=\textwidth]{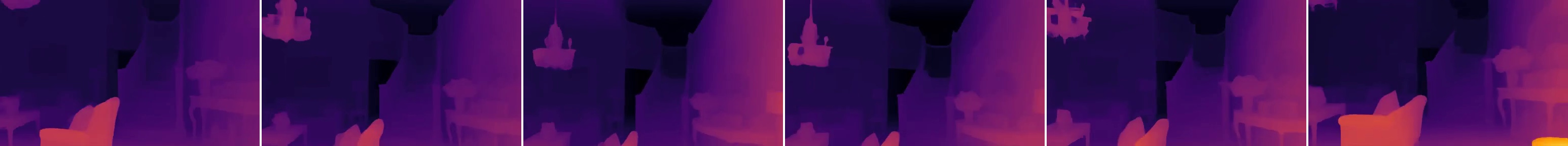} \\[2pt]
\textbf{Confidence-Filtered Point Cloud} \\[0pt]
\includegraphics[width=\textwidth]{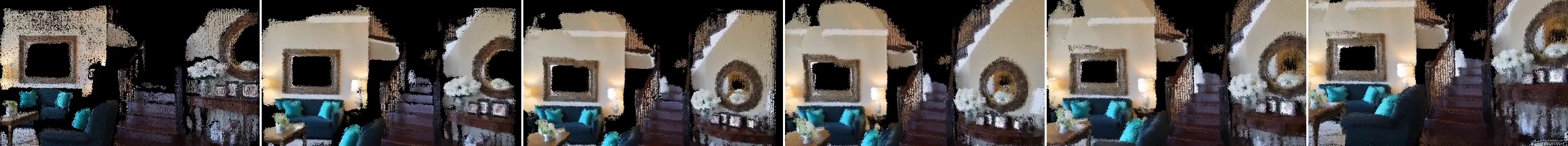}
\end{tabular}
\caption{\textbf{Gallery Sample 1.} Top to bottom: RGB, depth, confidence-filtered point cloud.}
\label{fig:supp_sample_1}
\end{figure}

\begin{figure}[H]
\centering
\footnotesize
\begin{tabular}{@{}c@{}}
\textbf{RGB} \\[0pt]
\includegraphics[width=\textwidth]{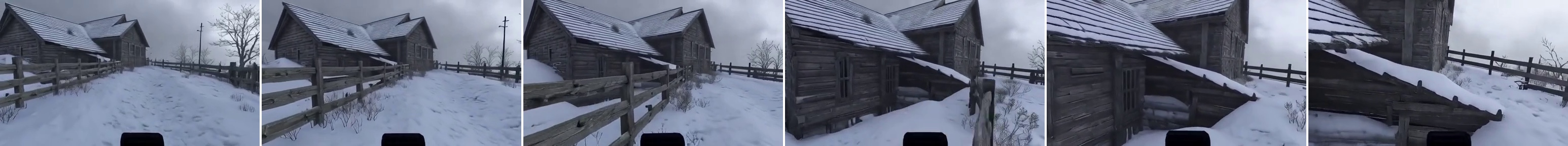} \\[2pt]
\textbf{Depth} \\[0pt]
\includegraphics[width=\textwidth]{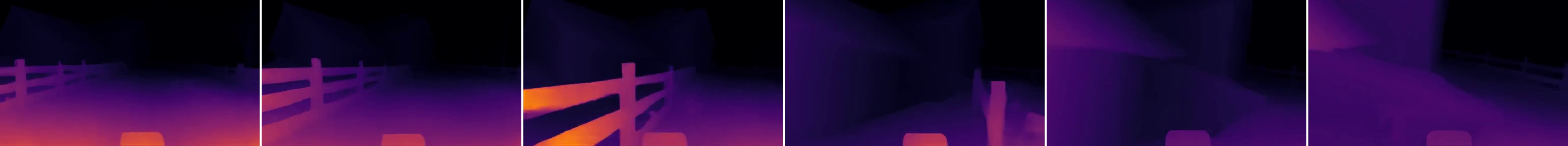} \\[2pt]
\textbf{Confidence-Filtered Point Cloud} \\[0pt]
\includegraphics[width=\textwidth]{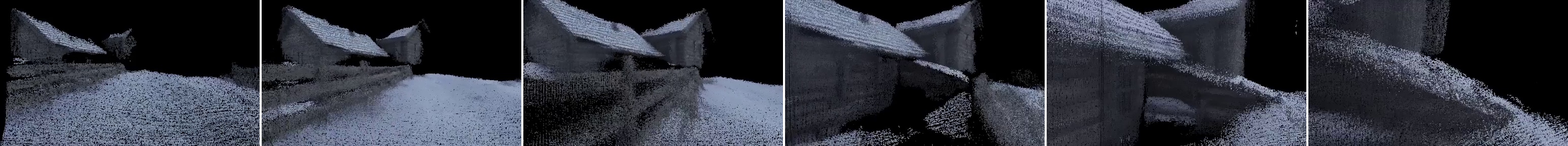}
\end{tabular}
\caption{\textbf{Gallery Sample 2.} Top to bottom: RGB, depth, confidence-filtered point cloud.}
\label{fig:supp_sample_2}
\end{figure}

\begin{figure}[H]
\centering
\footnotesize
\begin{tabular}{@{}c@{}}
\textbf{RGB} \\[0pt]
\includegraphics[width=\textwidth]{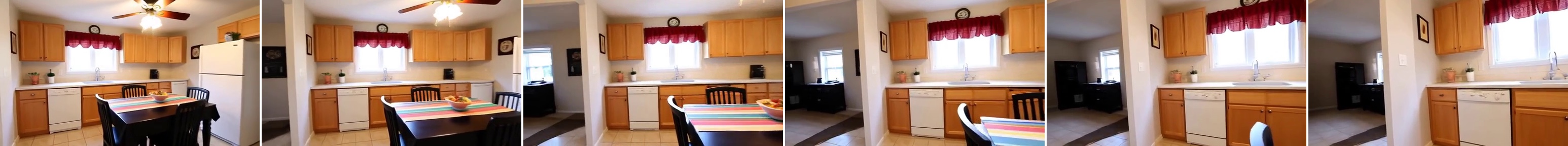} \\[2pt]
\textbf{Depth} \\[0pt]
\includegraphics[width=\textwidth]{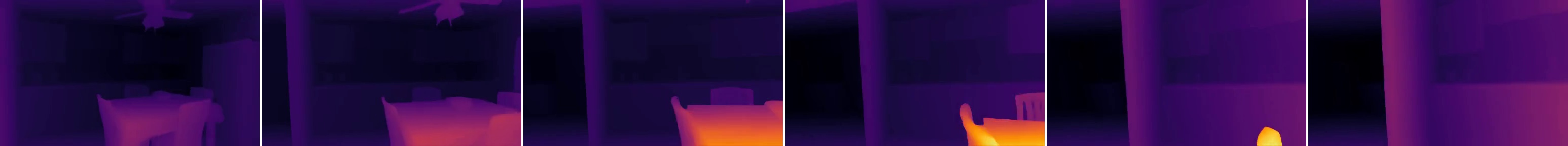} \\[2pt]
\textbf{Confidence-Filtered Point Cloud} \\[0pt]
\includegraphics[width=\textwidth]{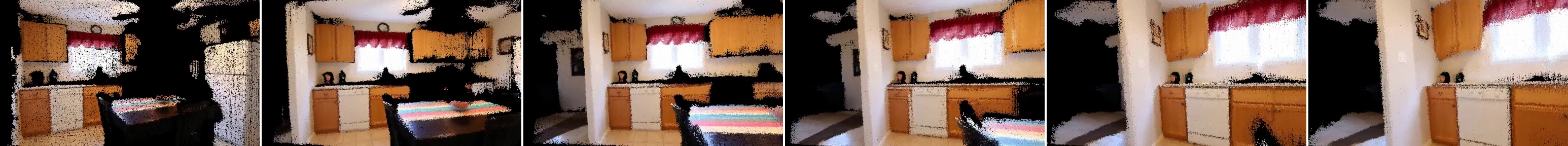}
\end{tabular}
\caption{\textbf{Gallery Sample 3.} Top to bottom: RGB, depth, confidence-filtered point cloud.}
\label{fig:supp_sample_3}
\end{figure}

\begin{figure}[H]
\centering
\footnotesize
\begin{tabular}{@{}c@{}}
\textbf{RGB} \\[0pt]
\includegraphics[width=\textwidth]{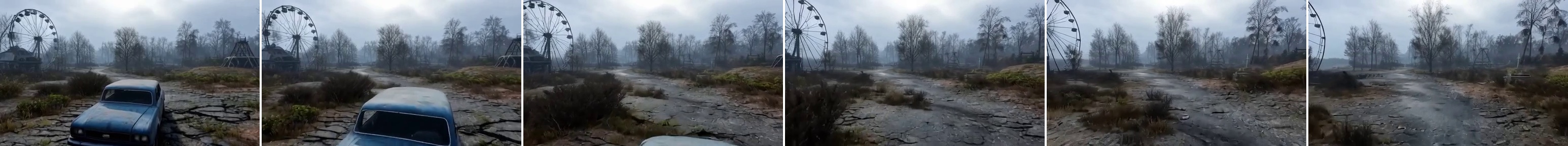} \\[2pt]
\textbf{Depth} \\[0pt]
\includegraphics[width=\textwidth]{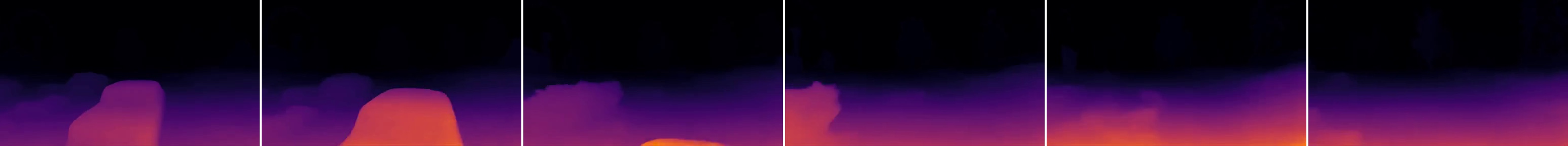} \\[2pt]
\textbf{Confidence-Filtered Point Cloud} \\[0pt]
\includegraphics[width=\textwidth]{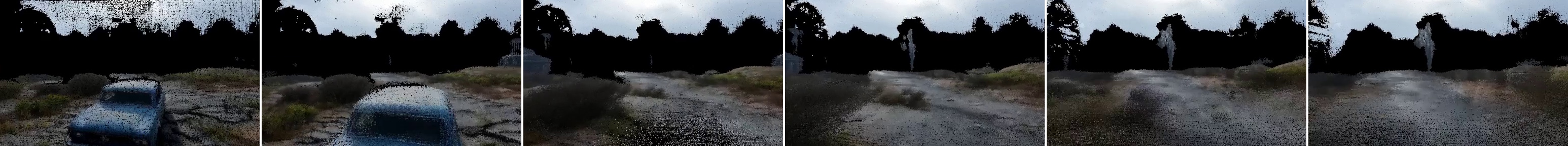}
\end{tabular}
\caption{\textbf{Gallery Sample 14.} Top to bottom: RGB, depth, confidence-filtered point cloud.}
\label{fig:supp_sample_14}
\end{figure}

\begin{figure}[H]
\centering
\footnotesize
\begin{tabular}{@{}c@{}}
\textbf{RGB} \\[0pt]
\includegraphics[width=\textwidth]{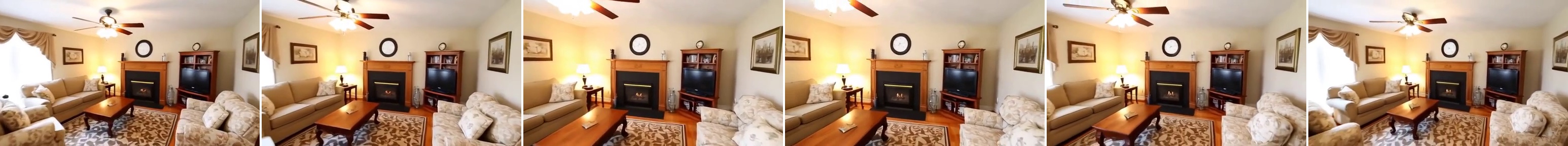} \\[2pt]
\textbf{Depth} \\[0pt]
\includegraphics[width=\textwidth]{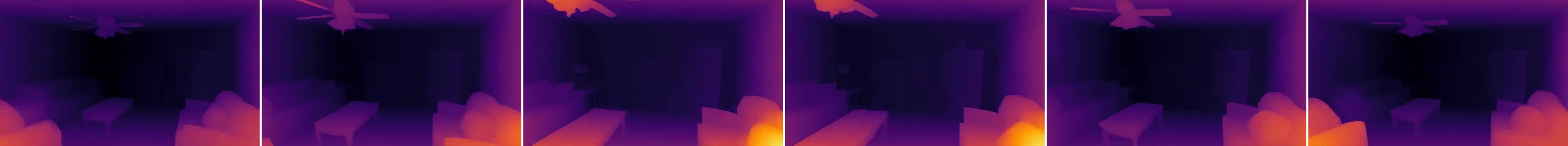} \\[2pt]
\textbf{Confidence-Filtered Point Cloud} \\[0pt]
\includegraphics[width=\textwidth]{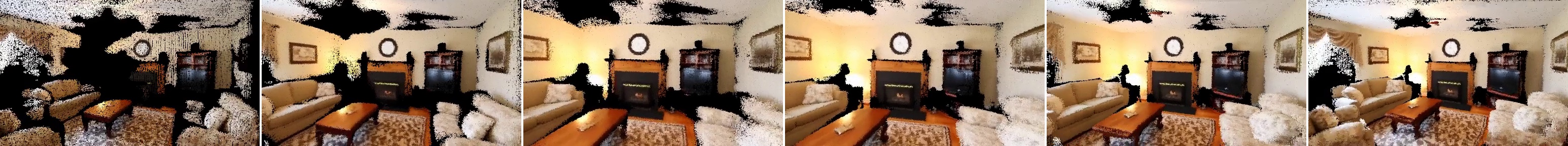}
\end{tabular}
\caption{\textbf{Gallery Sample 9.} Top to bottom: RGB, depth, confidence-filtered point cloud.}
\label{fig:supp_sample_9}
\end{figure}

\begin{figure}[H]
\centering
\footnotesize
\begin{tabular}{@{}c@{}}
\textbf{RGB} \\[0pt]
\includegraphics[width=\textwidth]{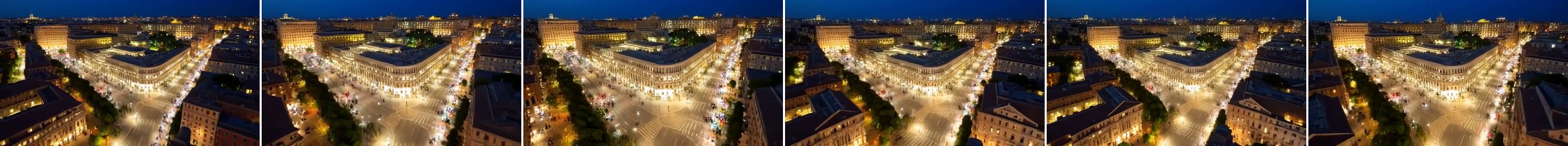} \\[2pt]
\textbf{Depth} \\[0pt]
\includegraphics[width=\textwidth]{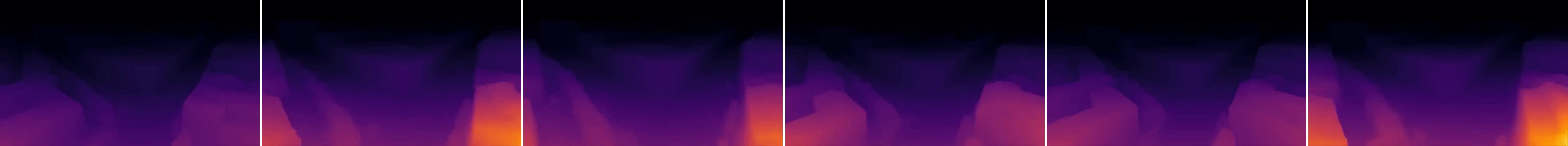} \\[2pt]
\textbf{Confidence-Filtered Point Cloud} \\[0pt]
\includegraphics[width=\textwidth]{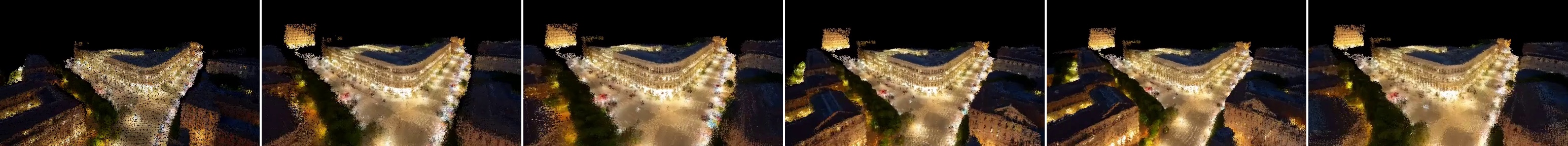}
\end{tabular}
\caption{\textbf{Gallery Sample 11.} Top to bottom: RGB, depth, confidence-filtered point cloud.}
\label{fig:supp_sample_11}
\end{figure}

\end{document}